\documentclass{article}

\usepackage[T1]{fontenc}
\usepackage{microtype}
\usepackage{graphicx}
\usepackage{booktabs}
\usepackage{hyperref}

\usepackage[preprint]{icml2026}
\usepackage{etoolbox}
\makeatletter
\patchcmd{\printAffiliationsAndNotice}{\par\ \\ \Notice@String}{}{}{\renewcommand{\Notice@String}{}}
\makeatother

\usepackage{amsmath}
\usepackage{amssymb}
\usepackage{mathtools}
\usepackage{amsthm}
\usepackage{bm}
\usepackage{multirow}
\usepackage{array}

\theoremstyle{plain}
\newtheorem{proposition}{Proposition}

\newtheorem{corollary}{Corollary}

\icmltitlerunning{Which Score Centering Errors Matter? Tail Approximation and Optimizer Dynamics in LLM RL}

\begin{document}
\lefthyphenmin=2\relax
\righthyphenmin=3\relax

\twocolumn[
\icmltitle{Which Score Centering Errors Matter?\texorpdfstring{\\}{ }
Tail Approximation and Optimizer Dynamics in LLM Reinforcement Learning}

\begin{icmlauthorlist}
\icmlauthor{Xiaokai Wei}{roblox}
\end{icmlauthorlist}

\icmlaffiliation{roblox}{Roblox Corporation, San Mateo, California, USA}
\icmlcorrespondingauthor{Xiaokai Wei}{xwei@roblox.com}
\icmlkeywords{LLM Reinforcement Learning, Score Centering, Off-Policy Estimation, Adaptive Optimization, Quantized Rollouts}

\vskip 0.22in
]

\printAffiliationsAndNotice{}

\begin{abstract}
Score centering for off-policy reinforcement learning requires an expectation over the rollout policy's vocabulary. To reduce communication, implementations transmit the top-$K$ probabilities and approximate the rest. How much does training benefit from recovering the missing information?

Under clipped importance sampling, one scalar suffices to recover the exact correction for every head token. The remaining error concerns how the effective mass is distributed within the tail. Although this residual accounts for most of the logit-space centering error, correcting it alone reduces average accuracy by 8.1 percentage points in a three-seed experiment on a 4B LLM. Once the total mass is correct, the drop shrinks to 0.3 points. At a lower learning rate, correcting the residual alone improves accuracy on average.

We also find that the scalar estimate that best preserves the batch gradient differs from the one that minimizes token-level error. Our estimator, log-normal score centering (LN-SC), uses the dispersion of the transmitted probability ratios to estimate the effective tail mass. With eight entries per token, it is competitive with top-32 centering on several reasoning and coding tasks at one quarter of the communication cost.

\end{abstract}

\section{Introduction}
\label{sec:intro}

In LLM reinforcement learning, the policy that generates a response can differ from the one used to compute its gradient. Rollout workers may use older weights, different kernels, or lower numerical precision \citep{yao2025offpolicy,piche2025pipelinerl,jiang2026modal}. When importance ratios are clipped, this mismatch can introduce systematic drift. Score centering (SC) removes the mean of the weighted score under the rollout policy \citep{marek2026score,liu2026driftdistance}.

Computing that mean requires a probability for every token in the vocabulary at every generation step. In our models, this would mean transmitting up to 248,000 probabilities per step. A practical alternative is to send only the $K$ most likely tokens and their probabilities \citep{marek2026score}. The learner knows how much probability remains in the tail, but how much does it need to know about the individual tokens?

\begin{figure*}[t]
    \centering
    \includegraphics[width=0.8\textwidth]{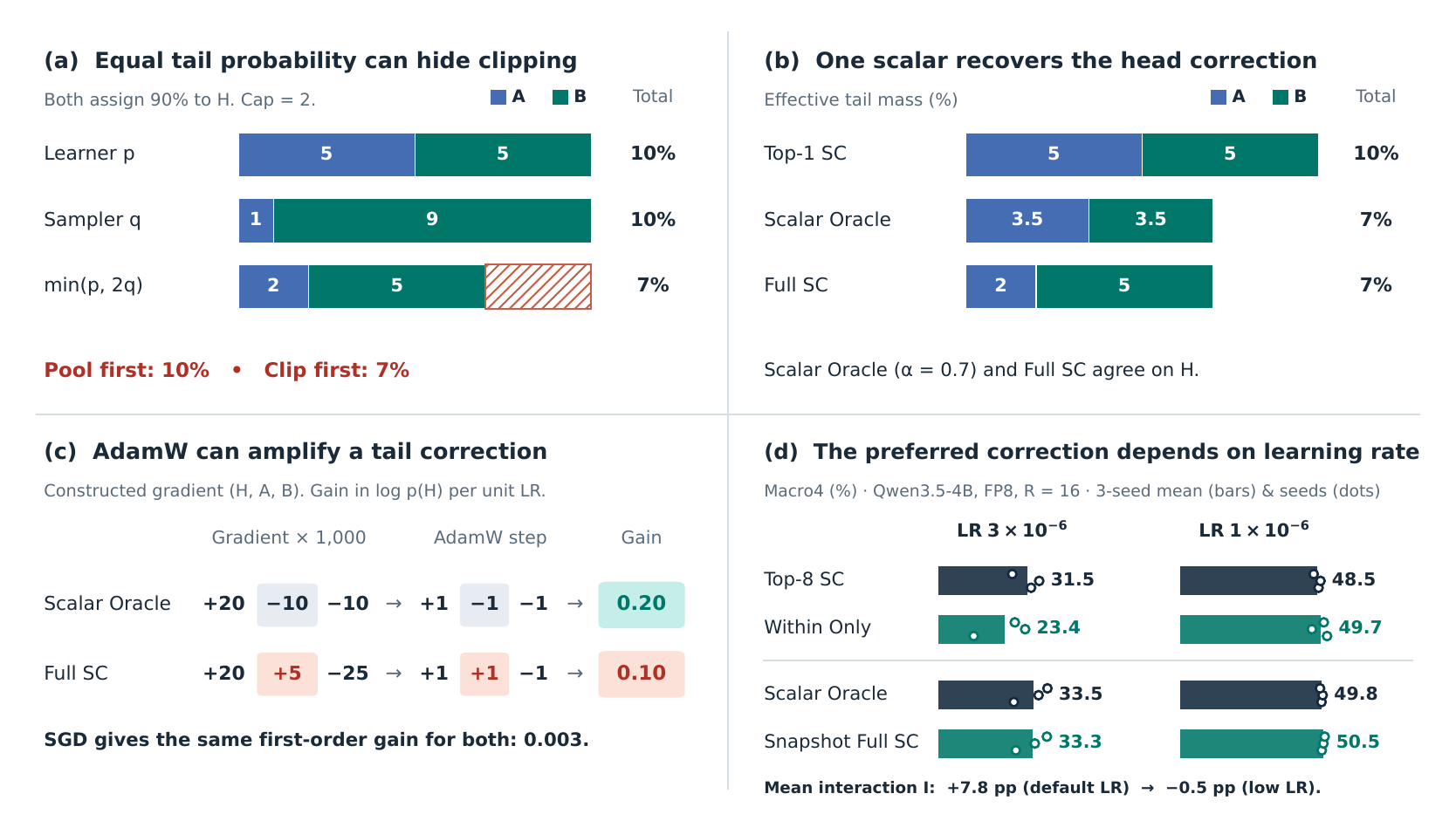}
    \vspace{-0.4em}
    \caption{\textbf{Which tail information matters?} (a) Clipping one of two tail tokens reduces their combined effective mass. (b) The Scalar Oracle recovers the head correction but allocates the mass differently from Full SC. (c) In a constructed gradient, one sign change halves the first-step AdamW gain in $\log p_H$ (Appendix~\ref{app:opt_nonorth}). (d) On Qwen3.5-4B, changing the learning rate changes the ranking of the four corrections. Bars show mean Macro4 accuracy and dots show individual seeds.}
    \label{fig:overview}
    \vspace{-0.5em}
\end{figure*}

Consider the three tokens in Figure~\ref{fig:overview}. Both policies assign 90\% probability to the same head token. They disagree only about how to split the remaining 10\%. Clipping reduces the tail's combined contribution to 7\%. Knowing that number alone recovers the exact correction for the head token. Correcting the two tail tokens individually requires knowing how they share the 7\%.

The larger error can be less useful to correct. On Qwen3.5-4B, the allocation within the tail accounts for most of the measured error. Yet restoring this component alone reduces average accuracy from 31.5\% to 23.4\% at the higher of two AdamW learning rates. At the lower rate, the same intervention improves accuracy on average.

This sensitivity makes the total mass an appealing target. Can we estimate it more accurately from the probabilities already available to the learner? We address this question in three steps.
\begin{itemize}
    \setlength{\itemsep}{1.5pt}\setlength{\parskip}{0pt}\setlength{\topsep}{3pt}
    \item We show when pooling tail tokens biases their effective mass and separate this error from the remaining allocation error (\S\ref{sec:rq1}, Props.~\ref{prop:persp}--\ref{prop:fisher}, Table~\ref{tab:five_algos}).
    \item We restore the two components independently and measure how their effects change with the optimizer and learning rate (\S\ref{sec:rq2}, Table~\ref{tab:opt_2x2}, Fig.~\ref{fig:opt_mech}).
    \item We develop LN-SC and examine how calibrating it to preserve the batch gradient differs from minimizing token-level errors (\S\ref{sec:rq3}, Tables~\ref{tab:main_prec}--\ref{tab:nine_domains}, Figs.~\ref{fig:cal_audit}--\ref{fig:16k}).
\end{itemize}

\section{Background and Setup}
\label{sec:setup}

\subsection{Score Centering}
\label{sec:setup_sc}

At a fixed prefix $s_t$, let $q=\mu(\cdot\mid s_t)$ denote the rollout distribution and $p=\pi_\theta(\cdot\mid s_t)=\mathrm{softmax}(z)$ the learner distribution. The logit gradient of $\log p_y$ is $e_y-p$, where $e_y$ is the one-hot vector for token $y$. With full support and exact importance ratios $r_v=p_v/q_v$, the weighted score has zero mean:
\[
\mathbb{E}_{y\sim q}[r_y(e_y-p)]=\sum_v p_v(e_v-p)=0.
\]
Adding a constant to the advantage therefore leaves the expected update unchanged. Truncated importance sampling (TIS) limits large weights with $f(r)=\min(r,C)$, where we use $C=2$ \citep{ionides2008truncated}. Clipping can break this cancellation.

For a general weight $f$, token $v$ contributes effective mass $c_v=q_v f(r_v)$. Write $M=\sum_v c_v$. The expected weighted score is $b(c)=c-Mp$. Given advantage $A$, full-vocabulary SC subtracts $b^*=b(c)$ before multiplying by $A$ \citep{marek2026score}:
\begin{equation}
\label{eq:full_sc}
g_{\mathrm{Full}} = A\bigl(f(r_y)(e_y - p) - b^*\bigr), \qquad y \sim q.
\end{equation}
The term $Mp$ makes each correction depend on every token. We study how to approximate $b^*$ for a given token-level weighting rule, leaving the choice between token and trajectory weighting to separate work \citep{bai2026tokenwise}.

\subsection{Top-\texorpdfstring{$K$}{K} Approximation}
\label{sec:setup_topk}

The sampler transmits the identities and probabilities of its $K$ most likely tokens, the head $H_t$, costing $8K$~B/token (64~B at $K=8$ versus 256~B at $K=32$). The learner can compute their effective masses exactly. For the remaining tokens $T_t$, it knows the totals $P_T=1-P_H$ and $Q_T=1-Q_H$, where $P_H=\sum_{h\in H_t}p_h$ and $Q_H=\sum_{h\in H_t}q_h$.

Standard top-$K$ SC assumes that the policies agree on the relative probabilities within the tail \citep{marek2026score}. Rescaling $\hat q_v=\rho_T p_v$ with $\rho_T=Q_T/P_T$ gives every tail token the same importance ratio. Its estimated effective mass is then $\hat c_v=\alpha p_v$, with $\hat\alpha_T^{\mathrm{std}}=\rho_T f(1/\rho_T)=\min(1,C\rho_T)$ under TIS.

More generally, keep $\hat c_h=c_h$ on the head and use any common multiplier $\alpha$ on the tail. Since $\sum_v p_v(e_v-p)=0$, the correction requires only $O(K)$ work:
\begin{equation}
\label{eq:flat_tail}
\hat{b}(\alpha) \;=\; \sum_{h \in H_t}(c_h - \alpha p_h)(e_h - p).
\end{equation}

Changing the scalar in Eq.~\eqref{eq:flat_tail} leaves the communication format unchanged.

\subsection{Experimental Setting}
\label{sec:setup_exp}

We use $R$ for the number of optimizer steps per rollout cycle. The four interventions in Section~\ref{sec:rq2} require a full distribution. We evaluate a frozen BF16 snapshot $\pi_{\mathrm{snap}}$ from the start of each cycle on the trainer. We weight the sampled token for the discrepancy between the sampler and this snapshot, then center the learner's score against $q_{\mathrm{snap}}$ (Appendix~\ref{app:infra}). The practical top-$K$ methods in Section~\ref{sec:rq3} use transmitted sampler probabilities directly. Our evaluations cover BF16, FP8, and W4A16 rollouts across Qwen3-4B, Qwen3.5-4B (248k vocabulary), Llama-8B, and the 256-expert Qwen3.5-35B-A3B MoE, with native 4-bit MXFP4 evaluated in Section~\ref{sec:rq3_fail} and Appendix~\ref{app:mxfp4}.

Reference KL uses the initial policy $\pi_{\mathrm{ref}}$ with coefficient $\beta_{\mathrm{ref}}\in\{0,0.01,0.02\}$. Only RSC uses reverse KL toward the rolling behavior policy ($\beta_{\mathrm{beh}}$). Macro4 averages MATH-500 accuracy, 16-sample pass@1 on AIME 2024 and 2025, and prompt-strict IFEval accuracy \citep{zhou2023ifeval}. Appendix~\ref{app:algo} gives model and evaluation details.

\section{What Does Top-\texorpdfstring{$K$}{K} Score Centering Get Wrong?}
\label{sec:rq1}

\subsection{Why Clipping and Aggregation Do Not Commute}
\label{sec:rq1_persp}

In Figure~\ref{fig:overview}a the learner assigns 5\% to each tail token. The sampler assigns 1\% to A and 9\% to B. At $C=2$, A can contribute at most 2\%, while B contributes the full 5\%. Pooling the tokens first hides A's loss because both policies assign 10\% to the tail. In general,
\begin{equation}
\label{eq:agg_clip}
\underbrace{\min(P_T,CQ_T)}_{\text{Pool, then clip }(\widehat M_T)}
\;\ge\;
\underbrace{\sum_{v \in T_t}\min(p_v, C q_v)}_{\text{Clip, then pool}\;(M_T^*)}.
\end{equation}

The inequality is strict when some ratios $p_v/q_v$ lie above $C$ and others below it. Even if we weight the score before centering \citep{dai2026score,han2026baselines}, pooling can therefore introduce a second source of error.

To see how the choice of weight matters, draw $v\sim p(\cdot\mid T_t)$ and let $X=q_v/p_v$, so $\mathbb{E}[X]=\rho_T$. The effective mass per unit of learner probability is $\psi_f(X)$, where $\psi_f(x)=xf(1/x)$. The exact multiplier $\alpha_T^*=M_T^*/P_T$ averages this function. Top-$K$ SC instead applies it to the average ratio.

\begin{proposition}[Tail Aggregation Bias]
\label{prop:persp}
For a nonnegative measurable weight $f$, the scalar bias is the Jensen gap
\[
\Delta_\alpha=\hat\alpha_T^{\mathrm{std}}-\alpha_T^*
=\psi_f(\mathbb E[X])-\mathbb E[\psi_f(X)].
\]
It vanishes for all tail distributions if and only if $f$ is affine. Concave weights give nonnegative bias and convex weights give nonpositive bias. For TIS the mass gap $\Delta_T=P_T\Delta_\alpha$ is positive exactly when $X$ has positive probability on both sides of $1/C$.
\end{proposition}

A bounded affine function on $(0,\infty)$ is constant. Thus every nonconstant bounded weight incurs bias on some tail distribution. For TIS, the gap peaks at $C^*=P_T/Q_T$, where the pooled tail reaches the cap:
\begin{equation}
\label{eq:tv_peak}
\max_{C > 0}\Delta_T(C) \;=\; P_T\,\mathrm{TV}\bigl(p(\cdot \mid T_t),\, q(\cdot \mid T_t)\bigr).
\end{equation}
The worst gap depends on both the size of the tail and how differently the policies distribute probability within it. Table~\ref{tab:five_algos} compares seven weighting rules. Appendices~\ref{app:proof_persp} and~\ref{app:proof_mis} give proofs and extensions.

\begin{table}[t]
\centering
\caption{\textbf{Effect of pooling under seven weighting rules.} The bias column refers to the multiplier. The next column describes the mass gap as $K$ increases.}
\label{tab:five_algos}
\setlength{\tabcolsep}{3.0pt}
\resizebox{\columnwidth}{!}{%
\begin{tabular}{lllllll}
\toprule
\textbf{Method} & $f(r)$ & $\psi_f(x)$ & \textbf{Curv.} & \textbf{$\Delta_\alpha$} & $\uparrow K$ & \textbf{Lost Tail Stat.} \\
\midrule
Vanilla SC & $1$ & $x$ & Affine & $0$ & $0$ & None ($Q_T$) \\
Exact IS & $r$ & $1$ & Affine & $0$ & $0$ & None ($P_T$) \\
TIS (Upper) & $\min(r, C)$ & $\min(1, Cx)$ & Concave & $\ge 0$ (strad.\ $\tfrac{1}{C}$) & $\downarrow$ & Mass $<1/C$ \\
Lower clip & $\max(r, L)$ & $\max(1, Lx)$ & Convex & $\le 0$ (strad.\ $\tfrac{1}{L}$) & $|\Delta_T|\downarrow$ & Mass $>1/L$ \\
Two-sided$^*$ & $\mathrm{clip}(r,L,U)$ & $\mathrm{clip}(1,Lx,Ux)$ & S-shaped & Either sign & Non-m. & Tails $\notin[\tfrac{1}{U},\tfrac{1}{L}]$ \\
Power$^\dagger$ & $r^a\,(0{<}a{<}1)$ & $x^{1-a}$ & Str.\ conc. & $>0$ (heterog.) & $\downarrow$ & $x^{1-a}$ spread \\
MIS & $r\mathbb{1}_{[l,u]}(r)$ & $\mathbb{1}_{[1/u, 1/l]}(x)$ & Discont. & Either sign & Non-m. & Band $[1/u,1/l]$ \\
\bottomrule
\end{tabular}}
\vspace{-0.3em}
\begin{flushleft}
\footnotesize $^*$Per-$\mathrm{sign}(A)$: PPO/DAPO \citep{schulman2017ppo,yu2025dapo} uses upper ($A{>}0$) or lower ($A{<}0$) clip; TOPR \citep{leroux2025topr} pairs $f{=}1$ ($A{\ge}0$) with $\min(r,1)$ ($A{<}0$). $^\dagger$Power core; SeqSC adds stopping (App.~\ref{app:proof_mis}).
\end{flushleft}
\vspace{-0.6em}
\end{table}

\subsection{How Much of the Missing Tail Can One Scalar Recover?}
\label{sec:rq1_fisher}

Why should an error on omitted tokens affect a token whose probability was transmitted exactly? Its own mass $c_h$ is known, but its correction also depends on the total mass. Writing $M_H=\sum_{h\in H_t}c_h$, we have
\begin{equation}
\label{eq:head_suff}
b_h^* = c_h - (M_H + M_T^*)p_h, \qquad h \in H_t.
\end{equation}
Every head correction depends on the tail through the same number, $M_T^*$. In Figure~\ref{fig:overview}b, setting $\alpha_T^*=0.7$ recovers the correction on $H$. The estimate assigns 3.5\% to each tail token, whereas their true contributions are 2\% and 5\%. The two errors cancel in the sum.

To separate errors in the sum from errors in its allocation, we use the dual Fisher norm $\|\Delta b\|_{F^\dagger}^2=\Delta b^\top F^\dagger\Delta b$, where $F=\mathrm{diag}(p)-pp^\top$. This squared norm determines the leading, second-order change in KL under a small natural-gradient step (Appendix~\ref{app:proof_fisher}).

\begin{proposition}[Head Sufficiency and Dual-Fisher Projection]
\label{prop:fisher}
Let $\delta_v=c_v-\alpha_T^*p_v$ for $v\in T_t$. These residuals sum to zero. For any weight $f$, setting $\alpha=\alpha_T^*$ recovers every head correction in Eq.~\eqref{eq:head_suff}. For any $\alpha\in\mathbb{R}$,
\begin{equation}
\label{eq:pythagorean}
\|\hat{b}(\alpha) - b^*\|_{F^\dagger}^2 \;=\; \underbrace{P_H P_T (\alpha - \alpha_T^*)^2}_{\text{1D Head--Tail Mass Error}} \;+\; \underbrace{\sum_{v \in T_t} \frac{\delta_v^2}{p_v}}_{\mathcal{E}_{\mathrm{within}}},
\end{equation}
Thus $\alpha_T^*$ uniquely minimizes the error for $P_HP_T>0$. The within-tail term is the same for every scalar.
\end{proposition}

\paragraph{Can the oracle scalar be recovered?}
Two samplers that assign $(5\%,5\%)$ and $(1\%,9\%)$ to the tail transmit the same head but require different multipliers. Even an observed tail draw need not resolve the ambiguity (Appendix~\ref{app:proof_fisher}).

We use the exact scalar as an experimental control. Let $g_{1\mathrm D}$ denote its gradient. Moving from top-$K$ to full centering then takes two steps:
\begin{equation}
\label{eq:decomp}
g_{\mathrm{Full}} = g_{\mathrm{Top}K} + \underbrace{(g_{1\mathrm{D}} - g_{\mathrm{Top}K})}_{d_{\mathrm{mass}}} + \underbrace{(g_{\mathrm{Full}} - g_{1\mathrm{D}})}_{d_{\mathrm{within}}}.
\end{equation}
The first step corrects the total mass. The second redistributes it within the tail. These steps are orthogonal in the dual Fisher geometry at a fixed prefix. Both can change future head probabilities through shared parameters.

\subsection{How Large Are These Errors in Practice?}
\label{sec:rq1_mag}

At $K=8$, the within-tail residual accounts for most (59\%--99.8\%) of the squared error on Qwen3.5-4B (Table~\ref{tab:mass_fraction}). The share due to the scalar still varies considerably. It rises from 0.16\% on fresh FP8 rollouts to 10.5\% under W4A16 and 40.9\% on stale FP8 rollouts with $R=64$.

A smaller tail can be harder to estimate per unit of mass. On Qwen3-4B with FP8 rollouts (setup in Appendix~\ref{app:offline_details}), increasing $K$ from 4 to 32 reduces $Q_T$ sixteenfold, yet the multiplier bias rises from 0.016 to 0.034. The total bias $\Delta_T=P_T\Delta_\alpha$ still cannot increase as the head grows under TIS (Appendix~\ref{app:proof_persp}). Because the within-tail residual accounts for most of the single-step logit error, we next test whether restoring it helps more than fixing the scalar mass error (Section~\ref{sec:rq2}).

\section{Which Errors Are Worth Correcting?}
\label{sec:rq2}

\begin{figure*}[t]
    \centering
    \includegraphics[width=0.79\textwidth]{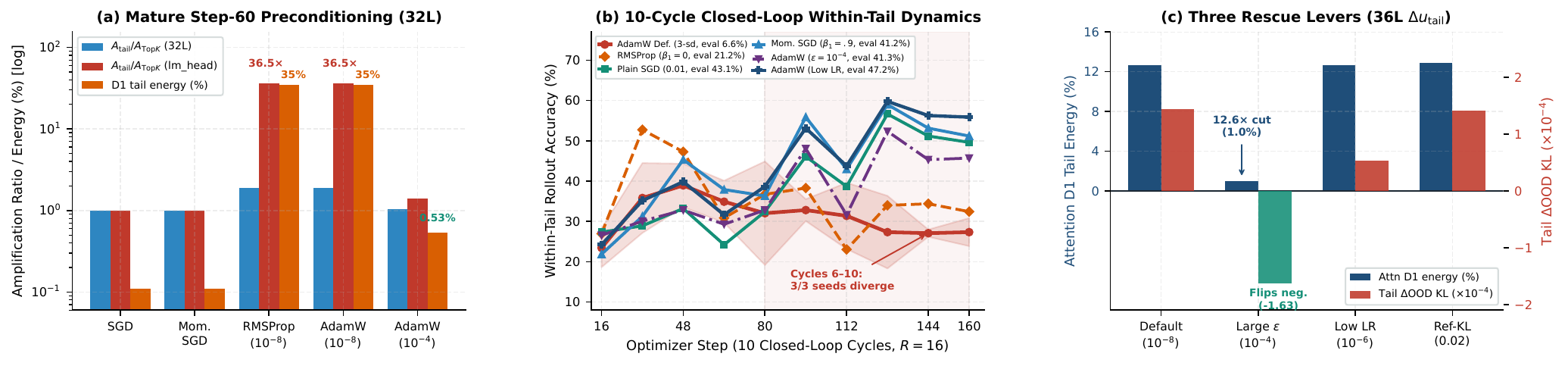}
    \vspace{-0.4em}
    \caption{\textbf{How optimizers respond to the within-tail correction.} (a) Relative amplification at step 60 on 32-layer Qwen3.5-4B; D1 denotes the lowest decile of second moments (34.7\% at $\epsilon{=}10^{-8}$, falling to 0.53\% at $\epsilon{=}10^{-4}$). (b) Ten-cycle Within Only closed-loop rollout accuracy trajectories (default AdamW: 3-seed mean$\pm$SD; legend reports final combined DAPO/AIME validation pass@1). (c) Single-step 36-layer Qwen3-4B tail-update diagnostics: $\epsilon{=}10^{-4}$ cuts Attention D1 tail energy $12.6\times$ (to 1.0\%) and flips collateral $\Delta$OOD KL negative ($-1.63{\times}10^{-4}$), low LR scales updates uniformly, and reference KL acts across steps.}
    \label{fig:opt_mech}
    \vspace{-0.3em}
\end{figure*}

\subsection{Is Correcting the Larger Error More Beneficial?}
\label{sec:rq2_2x2}

We restore the two components of Eq.~\eqref{eq:decomp} independently. Starting from \emph{Top-8 SC}, we either correct the total mass (\emph{Scalar Oracle}) or add the exact zero-sum residual while retaining the estimated mass (\emph{Within Only}). Applying both gives \emph{Snapshot Full SC}. We train Qwen3.5-4B with FP8 rollouts ($R=16$) under all four conditions at two AdamW learning rates with three paired seeds, for 24 runs.

At $3\times10^{-6}$, correcting only the mass raises mean Macro4 accuracy from 31.5\% to 33.5\%. Correcting only the residual lowers it to 23.4\% (Table~\ref{tab:opt_2x2}B). On MATH-500, the residual alone lowers accuracy in all three runs, by 15.2 percentage points on average.

Once the mass is correct, adding the same residual costs just 0.3 points of Macro4 accuracy on average, down from 8.1 points. For accuracy $Y$, we measure this interaction as
\begin{equation}
\label{eq:interaction}
I \;=\; (Y_{\mathrm{Full}} - Y_{\mathrm{Oracle}}) - (Y_{\mathrm{Within}} - Y_{\mathrm{Top8}})
\end{equation}
The mean interaction is 7.8 points on Macro4 and 13.2 on MATH-500. Seed~42 accounts for most of the Macro4 interaction. Adding the mass correction to Within Only improves Macro4 in all three seeds, by 9.9 points on average.

At $10^{-6}$, adding the residual alone improves Macro4 by 1.2 points on average. The mean interaction falls to $-0.5$ points. All three seeds show the same ordering (Figure~\ref{fig:overview}d). Mean accuracy rises from 48.5\% with Top-8 SC to 49.8\% with the Scalar Oracle and 50.5\% with Snapshot Full SC. For Snapshot Full SC, the standard deviation across seeds falls from 5.53 to 0.51 points.

\begin{table*}[t]
\centering
\caption{\textbf{Tail corrections on Qwen3.5-4B with FP8 rollouts ($R=16$).} All arms use the same BF16 snapshot protocol. Panel A compares optimizers on seed 42. Panel B reports Macro4 accuracy at two AdamW learning rates. The indicator pair denotes mass and residual corrections, respectively. Parentheses in the mean column report MATH-500 (M).}
\label{tab:opt_2x2}
\renewcommand{\arraystretch}{1.02}
\setlength{\tabcolsep}{2.4pt}
\resizebox{\textwidth}{!}{%
\begin{tabular}[t]{lcccccc}
\toprule
\textbf{Panel A: Matched Seed 1} & \textbf{Top-8} & \textbf{Oracle} & \textbf{Within} & \textbf{Full} & $\Delta_{\mathrm{W}}$ & $\Delta_{\mathrm{F}}$ \\
\midrule
Plain SGD ($\mathrm{LR}{=}0.01$) & 48.26 & --- & \textbf{49.96} & 46.59 & $+1.70$ & $-1.67$ \\
Plain SGD ($\mathrm{LR}{=}0.03$, $3\times$) & 41.91 & --- & 42.80 & \textbf{46.89} & $+0.89$ & $+4.98$ \\
Mom.\ SGD ($\beta_1{=}.9, 2{\times}10^{-3}$) & 48.73 & --- & \textbf{51.68} & 47.12 & $+2.95$ & $-1.61$ \\
RMSProp ($\beta_1{=}0, \epsilon{=}10^{-8}$) & 32.21 & --- & 36.37 & 31.42$^\dagger$ & $+4.16$ & $-0.79$ \\
AdamW (Def., $10^{-8}, 3{\times}10^{-6}$) & \textbf{32.76} & 26.68 & 12.51 & 27.38 & $-20.25$ & $-5.38$ \\
AdamW ($\epsilon{=}10^{-4}, 3{\times}10^{-6}$) & 46.94 & 46.69 & 45.12 & \textbf{48.41} & $-1.82$ & $+1.47$ \\
AdamW (Low LR $10^{-6}$) & 48.83 & 49.88 & \textbf{51.84} & 49.98 & $+3.01$ & $+1.15$ \\
\bottomrule
\end{tabular}%
\hspace{0.9em}%
\begin{tabular}[t]{lccc}
\toprule
\textbf{Panel B: 24-Run Factorial ($[42,101,202]$)} & \textbf{Seeds (\%)} & \textbf{Mean$\pm$SD (M500)} & \textbf{$\Delta$ vs.\ Top-8} \\
\midrule
Def.: Top-8 SC $(0,0)$ & 32.8 / 35.6 / 26.1 & 31.50$\pm$4.89 (44.8) & --- \\
Def.: Scalar Oracle $(1,0)$ & 26.7 / 35.4 / 38.5 & \textbf{33.53$\pm$6.14} (52.2) & $+2.03$ ($+7.4$ M) \\
Def.: Within Only $(0,1)$ & 12.5 / 30.7 / 27.0 & 23.40$\pm$9.61 (29.6) & $-8.10$ ($-15.2$ M) \\
Def.: Snap.\ Full SC $(1,1)$ & 27.4 / 34.1 / 38.3 & 33.26$\pm$5.53 (50.1) & $+1.76$ ($I{=}{+}7.83$) \\
\midrule
Low: Top-8 SC $(0,0)$ & 48.8 / 49.5 / 47.1 & 48.49$\pm$1.23 (70.7) & --- \\
Low: Scalar Oracle $(1,0)$ & 49.9 / 50.3 / 49.4 & 49.84$\pm$0.46 (72.4) & $+1.35$ (3/3 pos.) \\
Low: Within Only $(0,1)$ & 51.8 / 46.5 / 50.7 & 49.67$\pm$2.82 (74.0) & $+1.18$ ($+3.3$ M) \\
Low: Snap.\ Full SC $(1,1)$ & 50.0 / 50.6 / 51.0 & \textbf{50.51$\pm$0.51} (72.1) & \textbf{$+2.02$} ($I{=}{-}0.50$) \\
\bottomrule
\end{tabular}%
}
\vspace{-0.2em}
\begin{flushleft}
\footnotesize $^\dagger$The closing-tag rate falls to zero for RMSProp with full centering and for default Top-8 SC on seed 202. The interaction falls by 8.33 points on average and decreases in each paired run. The gain from adding mass to Within Only changes from 9.86 to 0.84 points. Adding the residual to the Scalar Oracle changes accuracy by $-0.27$ and $+0.67$ points at the higher and lower rates, respectively. Appendix~\ref{app:opt_audit} reports MATH-500 for Panel A.
\end{flushleft}
\vspace{-0.5em}
\end{table*}

\subsection{Why Logit-Space Orthogonality Can Disappear During Optimization}
\label{sec:rq2_opt}

At a single prefix the two corrections are orthogonal in the dual Fisher norm. During training they pass through the same model parameters. With logit Jacobian $J=\partial z/\partial\theta$, their parameter gradients have inner product $d_{\mathrm{mass}}^\top JJ^\top d_{\mathrm{within}}$, which can be nonzero.

Changing the angle between the gradients does not by itself make their updates interact. With SGD, adding the residual changes an unclipped step by the same amount whether or not the mass is correct. With AdamW, the gradient also determines the scale applied to each coordinate (Appendix Proposition~\ref{prop:opt}) \citep{loshchilov2019decoupled}.

In the constructed example in Figure~\ref{fig:overview}c, the residual raises one tail gradient and lowers the other by the same amount. Under SGD these changes cancel in the first-order gain in $\log p_H$. Under first-step AdamW with vanishing $\epsilon$, one gradient changes sign. The other grows in magnitude, but normalization removes that increase. The gain per unit learning rate falls from 0.20 to 0.10.

A related sensitivity persists at step 60 on Qwen3.5-4B. Rarely updated output rows can have small second moments and hence large effective learning rates. Relative to the Top-8 gradient, preconditioning amplifies the residual $1.89\times$ model-wide and $36.5\times$ in the output head (Figure~\ref{fig:opt_mech}a). Raising $\epsilon$ from $10^{-8}$ to $10^{-4}$ reduces the share of residual update energy in the lowest second-moment decile from 34.7\% to 0.53\%.

\subsection{Is Second-Moment Preconditioning Sufficient?}
\label{sec:rq2_synergy}

We compare SGD, Momentum SGD, RMSProp, and AdamW to separate momentum from adaptive scaling. We calibrate the SGD step sizes using early policy displacement (Appendix~\ref{app:opt_audit}) and also test a threefold increase in the SGD learning rate.

RMSProp shows the same output-head amplification as AdamW with matched second moments. Yet in the matched run, adding the residual to Top-8 SC raises RMSProp's Macro4 accuracy from 32.2\% to 36.4\% (Table~\ref{tab:opt_2x2}A). RMSProp still performs poorly overall, and its full-centering run loses the closing reasoning tag.

Adding the residual also helps in the matched SGD and Momentum SGD runs, even when we triple the plain SGD learning rate. This result complements earlier studies of SGD in language model RL \citep{mukherjee2026sgd,liu2026driftdistance,seqsc2026}. Together, the comparisons suggest that amplification alone is insufficient to explain the drop under AdamW.

The decline emerges late in training. With Within Only at the higher AdamW learning rate, mean DAPO/AIME validation accuracy reaches 28.3\% at cycle five. All three runs then decline, ending at 6.6\% on average (Figure~\ref{fig:opt_mech}b). Lowering the learning rate or increasing $\epsilon$ largely prevents this decline. The trajectories leave open how much of the effect comes from accumulated optimizer state and how much from changes in later rollouts.

The two interventions affect a single step differently (Figure~\ref{fig:opt_mech}c). On Qwen3-4B, a lower learning rate scales all updates uniformly. Raising $\epsilon$ to $10^{-4}$ instead reduces the share of attention update energy in the lowest second-moment decile from 12.6\% to 1.0\%. The change in out-of-distribution KL becomes negative ($-1.63\times10^{-4}$), while the task gain remains positive ($+5.5\times10^{-4}$).

\paragraph{Reference-policy regularization.}
On Qwen3-4B with BF16 rollouts, Snapshot Full SC trails Top-8 SC by 4.0 points on MATH-500 without reference KL. Its advantage rises to 0.1 and 3.0 points at $\beta_{\mathrm{ref}}=0.01$ and $0.02$, respectively. Section~\ref{sec:rq3_fail} examines how this regularization affects calibration.

\section{Can We Improve Score Centering Without Transmitting More Logits?}
\label{sec:rq3}

The Scalar Oracle recovers all head corrections while preserving the learner's relative probabilities within the tail. Can we estimate its multiplier from the information already available to the trainer?

\begin{figure*}[t]
    \centering
    \includegraphics[width=0.9\textwidth]{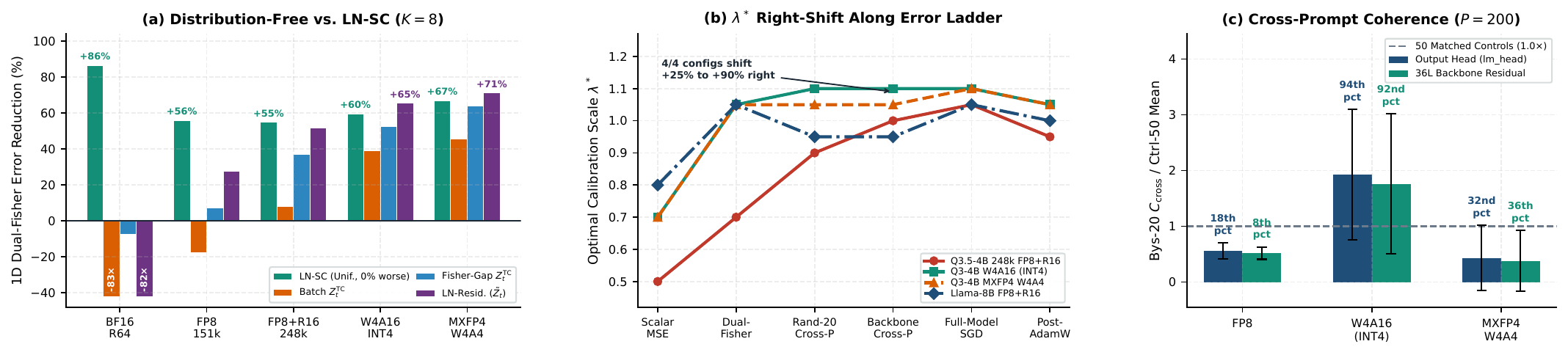}
    \vspace{-0.3em}
    \caption{\textbf{Choosing a calibration scale.} (a) Reduction in the mass component of squared Fisher error relative to Top-8 SC ($K=8$, $B_{\mathrm{cal}}=8{,}192$, 200 held-out trials); LN-SC (Uniform) never degrades across regimes while hybrid $\widetilde{Z}_t$ leads on 4-bit. (b) Values of $\lambda$ that minimize error against the Scalar Oracle across six computation stages ($P=64\times 4$ rollouts); most of the upward shift precedes AdamW. (c) Cross-prompt coherence of Bys-20 relative to 50 matched control sets ($P=200$ prompts); percentiles depend on precision.}
    \label{fig:cal_audit}
    \vspace{-0.4em}
\end{figure*}

\subsection{Can We Estimate the Missing Correction from Sampled Tokens?}
\label{sec:rq3_distfree}

Even when a sampled token falls outside the transmitted head, the learner knows its rollout probability. We can use this observation to estimate the mass lost to clipping, $\Delta_T=\widehat M_T-M_T^*$. On a tail draw we compare the weight predicted by the pooled ratio $\bar r_T=P_T/Q_T$ with the observed weight:
\begin{equation}
\label{eq:ztc}
Z_t^{\mathrm{TC}} = \mathbb{1}[y_t \in T_t]\bigl[\min(\bar{r}_T, C) - \min(r_{y_t}, C)\bigr],
\end{equation}
For $Q_T>0$, this estimator lies in $[-C,C]$ and has expectation $\Delta_T$. Its variance is at most $C^2Q_T$ (Appendix~\ref{app:distfree_proof}).

The difficulty is relative precision. A batch of 8,192 tokens from Qwen3-4B with FP8 rollouts contains about 75 tail observations at $K=8$ and only 12 at $K=32$. Relative RMSE reaches 279\% at $K=8$ and 819\% at $K=32$. Across 200 trials, the dispersion model below gives more consistent estimates in these settings (Figure~\ref{fig:cal_audit}a). A hybrid estimator performs best in the two 4-bit settings (Table~\ref{tab:offline_gap_audit}).

\subsection{Accounting for Tail Dispersion (LN-SC)}
\label{sec:rq3_method}

\begin{table*}[t]
\centering
\caption{\textbf{Training results by model and precision.} Communication counts additional sampler bytes per token. Math columns give MATH-500 / Macro4 (\%), except the 35B model, which reports DAPO / AIME 2025 without R3 \citep{ma2025r3}. All LN-SC variants use $K=8$. Reference KL is off, and only RSC uses behavior KL. Dashes indicate missing runs.}
\label{tab:main_prec}
\renewcommand{\arraystretch}{0.93}
\resizebox{\textwidth}{!}{%
\begin{tabular}{lcccccccc}
\toprule
\textbf{Method} & \textbf{Comm.} & \textbf{BF16 Math} & \textbf{FP8 Math} & \textbf{FP8 248k} & \textbf{Llama-8B} & \textbf{W4A16 4B} & \textbf{W4A16 35B} & \textbf{ALF / Craft / LCB} \\
 & (B/tok) & (Q3-4B) & (Q3-4B) & (Q3.5-4B) & (FP8 $R{=}64$) & (INT4-g32) & (MoE, 0 R3) & (val\% / Ach / p@1) \\
\midrule
Std TIS (no SC) & 0 & --- & 56.4 / 33.3 & 0.2 / 13.6 & 0.0 / 17.7 & --- & 42.4 / 25.2$^*$ & 0.0 / 0.00 / --- \\
Snapshot Full SC & 0 & 52.8 / 31.4 & --- & 39.0 / 27.4 & --- & --- & --- & 61.3 / 0.15 / --- \\
Top-32 RSC ($\beta_{\mathrm{beh}}{=}.01$) & 256 & --- & 53.3 / 28.8 & --- & \textbf{62.0} / \textbf{39.8} & 3.4 / --- & 64.9 / 31.7 & 82.9 / \textbf{3.52} / 14.8 \\
Top-32 SC & 256 & 58.2 / 32.3 & 59.7 / 33.2 & \textbf{61.1} / \textbf{42.1} & 56.9 / 37.0 & 40.2 / --- & 36.4 / 12.3 & \textbf{95.3} / 1.98 / 15.6 \\
Top-8 SC & 64 & 56.8 / 32.2 & 56.3 / 31.9 & 45.3 / 35.5 & 57.7 / 34.1 & 1.7 / 12.2 & --- & 0.0 / --- / --- \\
\midrule
LN-SC (Uniform) & 64 & 58.6 / 33.9 & 49.2 / 23.3 & 37.7 / 30.0$^\dagger$ & 0.0 / 16.3 & 22.0 / 17.2$^\S$ & 45.6 / 26.9$^\S$ & 66.9$^\S$ / --- / 15.0$^\S$ \\
LN-SC (Fixed, $\lambda{=}1$) & 64 & 54.7 / 32.0 & 60.3 / 35.2 & 50.0 / 32.9$^\dagger$ & 56.5 / 35.0 & 0.0 / 8.8 & 64.6 / 34.6$^\ddagger$ & 67.2 / --- / \textbf{16.5} \\
LN-SC (Bys-20 / U4)$^\ddagger$ & 64 & \textbf{65.1} / \textbf{37.3} & \textbf{63.0} / \textbf{35.5} & 57.1 / 36.2$^\dagger$ & 55.4 / 37.5 & \textbf{51.0} / \textbf{26.3} & \textbf{69.2} / \textbf{35.4} & 92.7$^\ddagger$ / --- / 16.3 \\
\bottomrule
\end{tabular}}
\vspace{-0.2em}
\begin{flushleft}
\footnotesize $^*$With R3, 35B TIS scores 0.4\% / 0.2\%. $^\dagger$MATH-500 scores for seeds 42, 101, and 202 are 2.9 / 59.6 / 50.7 (Uniform), 56.5 / 50.7 / 42.9 (Fixed), and 60.6 / 52.3 / 58.4 (Bys-20). The respective Macro4 standard deviations are 13.8, 3.8, and 2.0 points. $^\S$Three-seed standard deviations for Uniform are 24.4 (W4A16 4B), 23.0 (35B), 5.3 (ALFWorld), and 0.9 (LiveCodeBench). $^\ddagger$Bys-20 applies to math and code, U4 to ALFWorld. On ALFWorld, fixed $\lambda=0.80$ scores 88.7\%. On 35B, Fixed scores 85.7\% on MATH-500.
\end{flushleft}
\vspace{-0.4em}
\end{table*}

\paragraph{Why dispersion matters.}
Two policies can agree on the total tail mass even when their ratios vary enough for many tokens to clip. We model $X=q_v/p_v$ under $v\sim p(\cdot\mid T_t)$ as log-normal. The observed mean $\rho_T$ fixes the location of $\log X$ at $\log\rho_T-\sigma_T^2/2$, leaving only its standard deviation $\sigma_T$ to estimate. With $z_T=\log(C\rho_T)/\sigma_T$, integrating $\min(1,CX)$ gives (Appendix~\ref{app:ln_deriv})
\begin{equation}
\label{eq:ln_alpha}
\hat{\alpha}_T^{\mathrm{LN}} \;=\; \Phi\!\left(z_T - \frac{\sigma_T}{2}\right) \;+\; C\rho_T\,\Phi\!\left(-z_T - \frac{\sigma_T}{2}\right).
\end{equation}
Here $\Phi$ is the standard normal CDF. The first term accounts for unclipped tokens and the second for clipped tokens. With equal tail masses and $C=2$, increasing $\sigma_T$ from 0 to 1 to 2 reduces the predicted multiplier from 1 to 0.809 to 0.435. Standard SC predicts 1 throughout. At zero dispersion the two rules agree.

\paragraph{Estimating dispersion from the head.}
The learner can measure the spread of log ratios on the transmitted head, $\sigma_{H,t}=\operatorname{std}_{h\in H_t}(\log q_h-\log p_h)$. We set $\sigma_{T,t}=\lambda\sigma_{H,t}$ and substitute Eq.~\eqref{eq:ln_alpha} into Eq.~\eqref{eq:flat_tail}. LN-SC (Fixed) uses $\lambda=1$, assuming the same dispersion in the head and tail.

We can also estimate $\lambda$ from observed tail draws. Under the log-normal model, twice the KL divergence from the conditional rollout distribution to the conditional learner distribution equals $\sigma_{T,t}^2$. Algorithm~\ref{alg:lnsc} uses a clipped $k_3$ estimate \citep{schulman2020kl} and smooths the scale over successive batches.

Uniform weights each draw equally. Bystander uses $w_t=1+10P_{B,t}$, where $P_{B,t}$ is the learner's mass on a selected set of tokens. Both variants share two scalar sums across trainer workers and require no extra sampler data.

\begin{figure*}[t]
    \centering
    \includegraphics[width=0.71\textwidth]{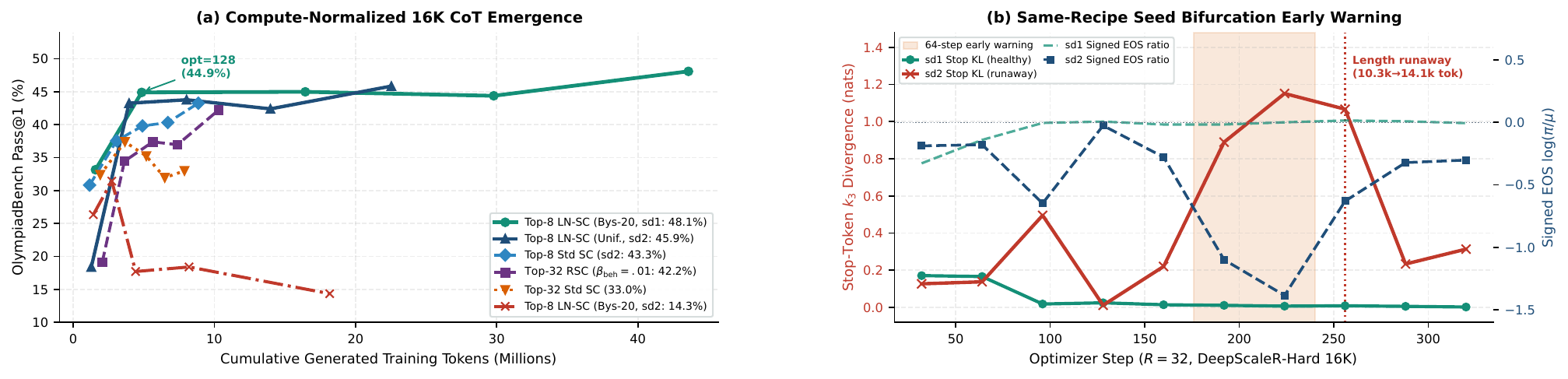}
    \vspace{-0.3em}
    \caption{\textbf{Long-context training on DeepScaleR-Hard (16K).} (a) OlympiadBench pass@1 against cumulative generated training tokens; 64-byte Top-8 methods exceed Top-32 SC (33.0\%), and Bys-20 reaches 44.9\% by step 128 in seed 1. (b) In seed 2 of Bys-20, stop-token $k_3$ divergence increases sharply 64 steps before response lengths run away (10.3k to 14.1k tokens). Table~\ref{tab:16k} gives the final scores for all runs, with two seeds per 64-byte method.}
    \label{fig:16k}
    \vspace{-0.3em}
\end{figure*}

\subsection{What Should a Tail Calibrator Optimize?}
\label{sec:rq3_bys}

A small error repeated across prompts can matter more than larger errors that cancel. Let $e_t=\hat\alpha_{T,t}-\alpha_{T,t}^*$ and let $a_t$ be the sensitivity of token $t$'s parameter gradient to its multiplier, including the advantage and loss normalization. Before clipping the batch gradient, the squared error is
\begin{equation}
\label{eq:coherence}
\Bigl\|\sum_t e_t a_t\Bigr\|^2 \;=\; \sum_t e_t^2 \|a_t\|^2 \;+\; \sum_{t \neq s} e_t e_s \langle a_t, a_s \rangle.
\end{equation}
The first term weights each squared error by the sensitivity of the corresponding gradient. The second measures whether errors reinforce or cancel across positions, within and across prompts. Scalar MSE ignores both effects.

We sweep $\lambda$ from 0 to 1.35 and compare each estimate with the Scalar Oracle (Figure~\ref{fig:cal_audit}b). Across four configurations, the scale minimizing scalar MSE ranges from 0.50 to 0.80. The scale minimizing full-model SGD error ranges from 1.05 to 1.10. After applying AdamW with the step-60 state, it lies between 0.95 and 1.05.

Most of the shift therefore precedes AdamW. On W4A16 and MXFP4, Fisher weighting alone moves the optimum from 0.70 to 1.05. On FP8 Qwen3.5-4B, it moves from 0.50 to 0.70 under Fisher weighting and reaches 1.00 for the aggregated backbone gradient (Table~\ref{tab:lambda_shift}).

We also compare Uniform with Bys-20, which emphasizes contexts where the learner assigns high probability to 20 common function words. Across all four configurations, Uniform has lower scalar MSE and Bys-20 has lower full-model SGD error (Table~\ref{tab:lambda_shift}). On FP8 Qwen3.5-4B, Bys-20 increases scalar MSE by 15.4\% but reduces SGD and AdamW errors by 22.7\% and 21.7\%, respectively. On Llama-8B the AdamW errors nearly coincide.

Bys-20 ranks high among matched controls for cross-prompt coherence on W4A16 and low on FP8 (Figure~\ref{fig:cal_audit}c). Coherence alone therefore offers an incomplete explanation of the FP8 gain.

\subsection{How Well Does LN-SC Work in Training?}
\label{sec:rq3_eval}

\begin{table*}[t]
\centering
\caption{\textbf{Reference KL across nine domains.} Each cell reports a single FP8 run. GDPO uses two rollout schedules. Top-8 methods transmit 64 bytes per token and Top-32 SC transmits 256.}
\label{tab:nine_domains}
\renewcommand{\arraystretch}{0.92}
\resizebox{\textwidth}{!}{%
\begin{tabular}{lcccc|ccccc}
\toprule
 & \multicolumn{4}{c|}{\textbf{$\beta_{\mathrm{ref}} = 0$ (Zero Reference KL)}} & \multicolumn{5}{c}{\textbf{$\beta_{\mathrm{ref}} = 0.01$ (Reference-Policy KL)}} \\
\textbf{Domain (Metric)} & \textbf{Top-32 SC} & \textbf{Top-8 SC} & \textbf{LN-Unif} & \textbf{LN-Bys20} & \textbf{Std TIS} & \textbf{Top-32 SC} & \textbf{Top-8 SC} & \textbf{LN-Unif} & \textbf{LN-Bys20} \\
\midrule
Game-2048 (avg) & 0.356 & 0.365 & \textbf{0.370} & 0.369 & 0.270 & 0.299 & 0.309 & \textbf{0.341} & 0.340 \\
Maze-15$\times$15 (avg / sol\%) & .390 (25) & .206 (2) & \textbf{.578 (44)} & .266 (8) & .304 (16) & .133 (9) & .316 (16) & .472 (34) & \textbf{.581 (45)} \\
Sokoban (solved\%) & 5.9 & 0.0 & \textbf{8.6} & 0.8 & 0.0 & 0.0 & 0.0 & 0.0 & 0.0 \\
Minesweeper (avg) & 0.048 & \textbf{0.105} & 0.080 & \textbf{0.105} & 0.000 & 0.000 & 0.0004 & 0.000 & 0.000 \\
ZebraLogic-v2 (avg / sol\%) & .222 (2.5) & .165 (0.2) & \textbf{.266 (5.7)} & .246 (3.3) & .240 (3.7) & .217 (1.0) & .229 (2.7) & .228 (2.3) & \textbf{.252 (4.3)} \\
Countdown-Hard (avg) & 0.0039 & 0.0020 & 0.0039 & \textbf{0.0117} & 0.000 & 0.000 & 0.000 & 0.000 & 0.000 \\
Search QA HotpotQA (EM\%) & 55.0 & \textbf{60.4} & 55.8 & 57.6 & 49.8 & \textbf{54.8} & 53.6 & 52.4 & 49.8 \\
WebShop 1.18M (avg\%) & 71.8$^*$ & 66.1 & 63.4 & \textbf{69.0} & 60.3 & \textbf{64.8} & 62.6 & 28.7 & 64.3 \\
GDPO $R{=}16$ (Macro4\%) & 17.5$^*$ & 28.3 & \textbf{32.4} & 16.4 & 19.3 & 39.9 & \textbf{44.3} & 28.4 & 23.9 \\
GDPO $R{=}64$ (Macro4\%) & 17.4$^*$ & 12.8 & 15.7 & 1.3 & 14.3 & 24.8 & \textbf{34.8} & 22.5 & 28.0 \\
\bottomrule
\end{tabular}}
\vspace{-0.2em}
\begin{flushleft}
\footnotesize $^*$Matched FP8 Top-32 SC WebShop/GDPO baselines from identical environments; all 10 rows use FP8 rollouts.
\end{flushleft}
\vspace{-0.8em}
\end{table*}

\paragraph{Calibration at a fixed communication budget.}
At 64 bytes per token, calibration can change the outcome of training (Table~\ref{tab:main_prec}). On W4A16 Qwen3-4B, Bys-20 reaches 51.0\% on MATH-500 compared with 1.7\% for Top-8 SC. On FP8 Qwen3.5-4B, Bys-20 averages 57.1\%, ahead of Fixed (50.0\%) in all three seeds. The standard deviations are 4.3 and 6.8 points, respectively. Uniform averages 37.7\% with a standard deviation of 30.5 points.

Fixed has lower single-step AdamW error than Bys-20 on this FP8 model (Table~\ref{tab:comm_est_opt}). Its lower final accuracy illustrates the limits of using a single update to predict training outcomes.

\paragraph{Comparison with top-32 centering.}
LN-SC transmits 64 bytes per token compared with 256 for Top-32 SC. On the 35B mixture-of-experts model under W4A16, DAPO accuracy rises from 36.4\% with Top-32 SC to 64.6\% with Fixed and 69.2\% with Bys-20. The difference is smaller on LiveCodeBench \citep{jain2025livecodebench}, where Fixed scores 16.5\% and Top-32 SC scores 15.6\%. On 16K reasoning, both Uniform and Top-8 SC exceed the single Top-32 run (Table~\ref{tab:16k}).

Top-32 SC retains an advantage on FP8 Qwen3.5-4B and ALFWorld \citep{shidfar2020alfworld}. Token choice matters particularly on ALFWorld: replacing Bys-20 with four punctuation and whitespace tokens (U4) raises accuracy from 12.8\% to 92.7\%, close to 95.3\% for Top-32 SC. On Crafter \citep{paglieri2024balrog}, we compare only the baselines in Table~\ref{tab:main_prec}.

\paragraph{Generalization beyond math.}
We evaluate puzzles, HotpotQA \citep{yang2018hotpotqa}, WebShop \citep{yao2022webshop}, and multi-reward training with GDPO \citep{liu2026gdpo}. Without reference KL, Uniform exceeds Top-32 SC in seven of ten single-seed settings, ties in one, and trails in two (Table~\ref{tab:nine_domains}).

\paragraph{Sampling instead of transmitting the head.}
Eight sampled IDs cost 32 bytes per token for unweighted centering \citep{lambert2026rlsystems}. Including their probabilities allows TIS weighting at 64 bytes. The unweighted variant changes the target and averages $30.6\pm29.1$\% on MATH-500 across three FP8 Qwen3.5-4B runs. At equal bandwidth and with TIS, Sample-8 scores 43.3\% in seed 1, compared with 56.5\% for Fixed and 60.6\% for Bys-20. In the offline FP8 comparison, its AdamW error against the Scalar Oracle is 22 times that of Fixed (Table~\ref{tab:comm_est_opt}).

\paragraph{Using additional probabilities to refine the scalar.}
We also transmit 32 entries but use ranks 9--32 only to refine the scalar for the top eight. Compared with correcting all 32 individually, this reduces AdamW error against the top-8 Scalar Oracle by factors of 1.7 on FP8 and 2.8 on W4A16 (Table~\ref{tab:comm_est_opt}). This comparison is offline and depends on the chosen reference.

\subsection{When Does Scalar Calibration Fail?}
\label{sec:rq3_fail}

\paragraph{Long-horizon stop-token drift.}
On 16K reasoning, Uniform and Top-8 SC achieve similar mean OlympiadBench accuracy (40.4\% and 40.8\%). Bys-20 reaches 48.1\% in one seed and 14.3\% in the other. In the failing run, stop-token divergence rises sharply 64 steps before responses lengthen, while $\lambda$ remains near one (Figure~\ref{fig:16k}b).

\paragraph{Reference KL.}
In a matched FP8 Qwen3.5-4B run, adding reference KL ($\beta_{\mathrm{ref}}=0.01$) raises Uniform's MATH-500 accuracy from 2.9\% to 65.9\%. Bys-20 falls from 60.6\% to 53.9\%. On GDPO, Top-8 SC gains 16 points at $R=16$ and 22 at $R=64$ (Table~\ref{tab:nine_domains}).

\paragraph{Sparse rewards.}
With the same reference penalty, all 15 runs on Sokoban, Minesweeper, and Countdown-Hard finish near zero. Every Sokoban and Minesweeper run encounters a positive reward, with a median discovery time of one cycle. None of those ten runs reaches the learning threshold, and only 1 of 5 does on Countdown-Hard (Table~\ref{tab:exploration}). The difficulty appears to lie in reinforcing successful behavior after discovery.

\paragraph{Extreme activation quantization.}
Under MXFP4, Bys-20 scores 69.3\%, 8.0\%, and 53.9\% on MATH-500. In the failed run, stop-token divergence jumps at step nine and responses reach 4,079 tokens out of 4,096, while divergence on the bystander tokens barely changes (Appendix~\ref{app:mxfp4}). Fixed scores 59.6\% in a separate run. As in long-context reasoning, an aggregate statistic can miss changes concentrated on tokens that govern termination.

\section{Related Work, Discussion, and Conclusion}
\label{sec:conclusion}

\paragraph{Off-policy LLM RL and numerical mismatch.}
Asynchronous training \citep{piche2025pipelinerl} motivates corrections for policy mismatch. These include truncated and asymmetric weighting \citep{espeholt2018impala,yao2025offpolicy,yu2026rethinking,zhou2026ais,yu2025dapo,leroux2025topr}, proximal weighting \citep{bai2026tokenwise}, and masking \citep{jiang2026modal}. Router alignment \citep{ma2025r3} and stochastic rounding \citep{gao2026faircast,behric2026sr} address discrepancies during execution and weight export. We study the approximation of centering given the remaining mismatch.

\paragraph{Score centering theory and low-bandwidth estimators.}
Prior work derives SC \citep{marek2026score,zhang2026sfc}, studies baseline invariance \citep{dai2026score,han2026baselines}, and connects centering to router replay \citep{aghajohari2026samplerreplay}. Extensions cover sequence-level stopping \citep{seqsc2026} and sampled estimates \citep{lambert2026rlsystems}. We characterize which corrections remain recoverable from a fixed head.

\paragraph{Adaptive optimization in LLM RL.}
SGD analyses \citep{liu2026driftdistance,mukherjee2026sgd} and reports of output-head amplification under AdamW \citep{minimax2026m4,minimax2026m4rl} motivate our comparison. We isolate the effects of mass and allocation across optimizers.

\paragraph{Practical guidance.}
At $K=8$, Fixed provides a simple baseline for FP8 math and coding. Its failure on W4A16 Qwen3-4B makes it worth testing adaptive calibration as well. Uniform performs well on several non-math tasks without reference KL. For Bystander, check the token set on the target task. If training deteriorates after restoring additional tail information, the learning rate and AdamW's $\epsilon$ are useful controls.

\paragraph{Limitations.}
The snapshot experiments isolate approximation errors under a common BF16 distribution. They cannot reproduce every numerical discrepancy in the sampler. Interaction magnitudes vary across seeds, and single runs in Tables~\ref{tab:opt_2x2}A and~\ref{tab:nine_domains} cannot establish failure rates. We evaluate Top-32$\to$8 only offline. A shared scale can also fail when a batch mixes rollout precisions (Appendix~\ref{app:neg_findings}).

\paragraph{Conclusion.}
One scalar recovers every head correction. Whether the remaining tail information improves training depends on the optimizer configuration. Even for that scalar, minimizing token-level error can favor a different estimate from preserving the batch gradient. Much of this difference arises before AdamW, when gradients from many positions combine in shared parameters.

\clearpage
{\setlength{\bibsep}{2.0pt}
\bibliography{references}

@article{marek2026score,
  title={Score Centering Stabilizes Off-Policy Reinforcement Learning},
  author={Marek, Martin and Ryabinin, Max},
  journal={arXiv preprint arXiv:2609.20807},
  year={2026}
}

@misc{liu2026driftdistance,
  title={Drift and Distance: When Is Score Centering Enough in Async {RL}?},
  author={Liu, Shu and Fang, Qi and Agarwal, Shubham},
  howpublished={RL Cookbook / Paper Instruments Technical Blog},
  year={2026}
}

@misc{jiang2026modal,
  title={Toward {RL} on Mixed-Precision, Mixed-Accelerator Samplers},
  author={Jiang, Nan},
  howpublished={Modal Research Blog},
  year={2026}
}

@misc{yao2025offpolicy,
  title={Your Efficient {RL} Framework Secretly Brings You Off-Policy {RL} Training},
  author={Yao, Feng and Liu, Liyuan and Zhang, Dinghuai and Dong, Chengyu and Shang, Jingbo and Gao, Jianfeng},
  howpublished={Technical Blog},
  year={2025}
}

@misc{zhang2026sfc,
  title={Score Function Centering: Why a Stale Rollout Does Not Have to Be Importance Sampled},
  author={Zhang, Y.},
  howpublished={Technical Blog},
  year={2026}
}

@article{yu2026rethinking,
  title={Rethinking Training-Inference Mismatch in {LLM} Reinforcement Learning: Where It Arises and How to Correct It},
  author={Yu, Tong and Zhao, Kai and Li, S. and others},
  journal={arXiv preprint arXiv:2609.32444},
  year={2026}
}

@article{zhou2026ais,
  title={{AIS}: Adaptive Importance Sampling for Quantized {RL}},
  author={Zhou, Jian and Shao, Wei and Zheng, L. and others},
  journal={arXiv preprint arXiv:2605.13907},
  year={2026}
}

@inproceedings{loshchilov2019decoupled,
  title={Decoupled Weight Decay Regularization},
  author={Loshchilov, Ilya and Hutter, Frank},
  booktitle={International Conference on Learning Representations (ICLR)},
  year={2019}
}

@inproceedings{espeholt2018impala,
  title={{IMPALA}: Scalable Distributed Deep-{RL} with Importance Weighted Actor-Learner Architectures},
  author={Espeholt, Lasse and Soyer, Hubert and Munos, Remi and Simonyan, Karen and Mnih, Volodymyr and Ward, Tom and Doron, Yotam and Firoiu, Vlad and Harley, Tim and Dunning, Iain and Legg, Shane and Kavukcuoglu, Koray},
  booktitle={International Conference on Machine Learning (ICML)},
  year={2018}
}

@article{ionides2008truncated,
  title={Truncated Importance Sampling},
  author={Ionides, Edward L.},
  journal={Journal of Computational and Graphical Statistics},
  volume={17},
  number={2},
  pages={295--311},
  year={2008}
}

@article{liu2025drgrpo,
  title={Understanding {R1}-Zero-Like Training: A Critical Perspective},
  author={Liu, Zichen and Chen, Changyu and Li, Wenjun and Qi, Penghui and Pang, Tianyu and Du, Chao and Lee, Wee Sun and Lin, Min},
  journal={arXiv preprint arXiv:2503.20783},
  year={2025}
}

@article{yu2025dapo,
  title={{DAPO}: An Open-Source {LLM} Reinforcement Learning System at Scale},
  author={Yu, Qiying and Zhang, Zheng and Zhu, Ruofei and Yuan, Yufeng and Zuo, Xiaochen and Yue, Yu and Fan, Tiantian and Liu, Gaohong and Liu, Lingjun and Liu, Xin and others},
  journal={arXiv preprint arXiv:2503.14476},
  year={2025}
}

@article{schulman2017ppo,
  title={Proximal Policy Optimization Algorithms},
  author={Schulman, John and Wolski, Filip and Dhariwal, Prafulla and Radford, Alec and Klimov, Oleg},
  journal={arXiv preprint arXiv:1707.06347},
  year={2017}
}

@misc{schulman2020kl,
  title={Approximating {KL} Divergence},
  author={Schulman, John},
  howpublished={Blog post, \url{http://joschu.net/blog/kl-approx.html}},
  year={2020}
}

@article{barlow1972statistical,
  title={Statistical Inference Under Order Restrictions},
  author={Barlow, Richard E. and Bartholomew, David J. and Bremner, J. M. and Brunk, H. D.},
  journal={Wiley Series in Probability and Mathematical Statistics},
  year={1972}
}

@article{shidfar2020alfworld,
  title={{ALFWorld}: Aligning Text and Embodied Environments for Interactive Learning},
  author={Shridhar, Mohit and Yuan, Xingdi and C{\^o}t{\'e}, Marc-Alexandre and Bisk, Yonatan and Trischler, Adam and Hausknecht, Matthew},
  journal={arXiv preprint arXiv:2010.03768},
  year={2020}
}

@article{paglieri2024balrog,
  title={{BALROG}: Benchmarking Agentic {LLM} and {VLM} Reasoning on Games},
  author={Paglieri, Davide and Cuppen, Bart and Coward, Samuel and Piterbarg, Ulyana and Wolczyk, Maciej and Khan, Akbir and Pignatelli, Eduardo and Kuci{\'n}ski, {\L}ukasz and Pinto, Lerrel and Fergus, Rob and Foerster, Jakob and Parker-Holder, Jack and Rockt{\"a}schel, Tim},
  journal={arXiv preprint arXiv:2411.13543},
  year={2024}
}

@inproceedings{yao2022webshop,
  title={{WebShop}: Towards Scalable Real-World Web Interaction with Grounded Language Agents},
  author={Yao, Shunyu and Chen, Howard and Yang, John and Narasimhan, Karthik},
  booktitle={Advances in Neural Information Processing Systems (NeurIPS)},
  year={2022}
}

@article{zhou2023ifeval,
  title={Instruction-Following Evaluation for Large Language Models},
  author={Zhou, Jeffrey and Lu, Tianjian and Mishra, Swaroop and Brahma, Siddhartha and Basu, Sujoy and Luan, Yi and Zhou, Denny and Hou, Le},
  journal={arXiv preprint arXiv:2311.07911},
  year={2023}
}

@article{he2024olympiadbench,
  title={{OlympiadBench}: A Challenging Benchmark for Promoting {AGI} with Olympiad-Level Bilingual Multimodal Scientific Problems},
  author={He, Chaoqun and Luo, Renjie and Bai, Yuzhuo and Hu, Shengding and Thai, Zhen Leng and Shen, Junhao and Hu, Jinyi and Han, Xu and Huang, Yuxiang and Zhang, Yuxiang and others},
  journal={arXiv preprint arXiv:2402.14008},
  year={2024}
}

@article{minimax2026m4,
  title={{MiniMax-M4}: Scaling Model Intelligence Under Compute Constraints},
  author={{MiniMax}},
  journal={arXiv preprint arXiv:2612.11484},
  year={2026}
}

@misc{minimax2026m4rl,
  title={Behind {MiniMax M4}'s {RL} and {MOPD}: Simple but Effective Algorithms at {3T} Scale},
  author={{MiniMax Research}},
  howpublished={Blog post, \url{https://www.minimax.io/blog/m4-rl-mopd}},
  year={2026}
}

@inproceedings{mukherjee2026sgd,
  title={Do We Need {Adam}? Surprisingly Strong and Sparse Reinforcement Learning with {SGD} in {LLMs}},
  author={Mukherjee, S. and others},
  booktitle={International Conference on Machine Learning (ICML)},
  year={2026}
}

@article{seqsc2026,
  title={Sequence-Level Score Centering Stabilizes Off-Policy {LLM} Reinforcement Learning},
  author={Zhang, Ruixiang},
  journal={arXiv preprint arXiv:2612.02448},
  year={2026}
}

@inproceedings{jain2025livecodebench,
  title={{LiveCodeBench}: Holistic and Contamination Free Evaluation of Large Language Models for Code},
  author={Jain, Naman and Han, King and Gu, Alex and Li, Wen-Ding and Yan, Fanjia and Zhang, Tianjun and Wang, Sida and Solar-Lezama, Armando and Sen, Koushik and Stoica, Ion},
  booktitle={International Conference on Learning Representations (ICLR)},
  year={2025}
}

@inproceedings{yang2018hotpotqa,
  title={{HotpotQA}: A Dataset for Diverse, Explainable Multi-Hop Question Answering},
  author={Yang, Zhilin and Qi, Peng and Zhang, Saizheng and Bengio, Yoshua and Cohen, William W. and Salakhutdinov, Ruslan and Manning, Christopher D.},
  booktitle={Empirical Methods in Natural Language Processing (EMNLP)},
  year={2018}
}

@inproceedings{liu2026gdpo,
  title={{GDPO}: Group reward-Decoupled Normalization Policy Optimization for Multi-reward {RL} Optimization},
  author={Liu, Shih-Yang and Dong, Xin and Lu, Ximing and Diao, Shizhe and Belcak, Peter and Liu, Mingjie and Chen, Min-Hung and Yin, Hongxu and Wang, Yu-Chiang Frank and Cheng, Kwang-Ting and Choi, Yejin and Kautz, Jan and Molchanov, Pavlo},
  booktitle={International Conference on Machine Learning (ICML)},
  series={Proceedings of Machine Learning Research},
  volume={306},
  pages={75978--76000},
  year={2026}
}

@article{ma2025r3,
  title={Stabilizing {MoE} Reinforcement Learning by Aligning Training and Inference Routers},
  author={Ma, Wenhan and Zhang, Hailin and Zhao, Liang and Song, Yifan and Wang, Yudong and Sui, Zhifang and Luo, Fuli},
  journal={arXiv preprint arXiv:2510.11370},
  year={2025}
}

@article{piche2025pipelinerl,
  title={{PipelineRL}: Faster On-policy Reinforcement Learning for Long Sequence Generation},
  author={Pich{\'e}, Alexandre and Kamalloo, Ehsan and Pardinas, Rafael and Chen, Xiaoyin and Bahdanau, Dzmitry},
  journal={arXiv preprint arXiv:2509.19128},
  year={2025}
}

@misc{dai2026score,
  title={What Does Score Centering Really Optimize?},
  author={Dai, Bo},
  howpublished={STACX Lab Technical Blog, \url{https://stacx-lab.github.io/blog/score-centering/}},
  year={2026}
}

@article{aghajohari2026samplerreplay,
  title={Sampler Replay: Train The Sampler Not The Trainer in Reinforcement Learning with Verifiable Rewards},
  author={Aghajohari, Milad and Chitsaz, Kamran and Chandar, Sarath and Sordoni, Alessandro and Noukhovitch, Michael and Courville, Aaron},
  journal={arXiv preprint arXiv:2611.41862},
  year={2026}
}

@misc{lambert2026rlsystems,
  title={From Classical {RL} to Frontier {LLMs}},
  author={Lambert, Nathan},
  howpublished={Online Lecture, \url{https://rlhfbook.com/teach/rl-systems-2026/}},
  year={2026}
}

@article{han2026baselines,
  title={Baselines and Score Centering in Policy Gradient Estimation},
  author={Han, Shuo and Hu, Ziqing},
  journal={arXiv preprint arXiv:2610.22263},
  year={2026}
}

@article{leroux2025topr,
  title={Tapered Off-Policy {REINFORCE}: Stable and Efficient Reinforcement Learning for {LLMs}},
  author={Le Roux, Nicolas and Bellemare, Marc G. and Lebensold, Jonathan and Bergeron, Arnaud and Greaves, Joshua and Fr{\'e}chette, Alex and Pelletier, Carolyne and Thibodeau-Laufer, Eric and Toth, S{\'a}ndor and Work, Sam},
  journal={arXiv preprint arXiv:2503.14286},
  year={2025}
}

@article{bai2026tokenwise,
  title={Enabling Token-wise Importance Sampling in Off-Policy {RLVR} with Proximal {KL} Regularization},
  author={Bai, Hao and Yao, Jiarui and Zhang, Tong},
  journal={arXiv preprint arXiv:2610.18738},
  year={2026}
}

@article{gao2026faircast,
  title={{bf16} Rounding Silently Discards Most {RL} Policy Updates: A Hidden Training-Inference Mismatch and an Unbiased One-Line Fix},
  author={Gao, Andrew and Gao, William},
  journal={arXiv preprint arXiv:2610.41073},
  year={2026}
}

@article{behric2026sr,
  title={Stochastic Rounding Enables End-to-End Low-Precision Asynchronous {RL}},
  author={Behric, Lejs},
  journal={arXiv preprint arXiv:2612.18291},
  year={2026}
}
\bibliographystyle{icml2026}}

\newpage
\appendix
\onecolumn

\section{Proofs and Theoretical Extensions}
\label{app:proofs}

\subsection{Aggregation Bias, Its Maximum, and the Effect of Increasing the Head Size}
\label{app:proof_persp}

\paragraph{Proof of Proposition~\ref{prop:persp}.}
Let $X = q_v / p_v$ under $v \sim p(\cdot \mid T_t)$, so $\mathbb{E}[X] = \sum_{v \in T_t}(p_v / P_T)(q_v / p_v) = Q_T / P_T = \rho_T$. Since $c_v = q_v f(p_v / q_v) = p_v X_v f(1/X_v) = p_v \psi_f(X_v)$, we have
\[
\alpha_T^* = \frac{1}{P_T}\sum_{v \in T_t} c_v = \mathbb{E}_{p|T_t}[\psi_f(X)], \qquad
\hat{\alpha}_T^{\mathrm{std}} = \rho_T f(1/\rho_T) = \psi_f(\mathbb{E}_{p|T_t}[X]).
\]
The difference is the Jensen gap $\psi_f(\mathbb{E}[X])-\mathbb{E}[\psi_f(X)]$. To check its sign, take $x_1,x_2>0$ and $x_\theta=\theta x_1+(1-\theta)x_2$ for $0\le\theta\le1$. Then
\[
\frac{1}{x_\theta}=\frac{\theta x_1}{x_\theta}\frac{1}{x_1}
+\frac{(1-\theta)x_2}{x_\theta}\frac{1}{x_2}.
\]
The coefficients sum to one. Applying concavity of $f$ and multiplying by $x_\theta$ proves concavity of $\psi_f$. The same argument works for convexity. Since $f(r)=r\psi_f(1/r)$, the converse also holds. Jensen's inequality now gives the claimed signs. If neither curvature condition holds, two-point distributions can yield either sign.

If the gap vanishes for every two-point distribution, $\psi_f$ satisfies the affine interpolation identity. Thus $\psi_f(x)=ax+b_0$, or equivalently $f(r)=a+b_0r$. Conversely, affine functions commute with expectation.

For piecewise-linear concave TIS ($f(r) = \min(r, C)$), using $\min(u, v) = \frac{1}{2}(u + v - |u - v|)$ gives the exact triangle-inequality mass gap:
\begin{equation}
\label{eq:tis_exact}
\begin{aligned}
\Delta_T &= \min(P_T, C Q_T) - \sum_{v \in T_t}\min(p_v, C q_v)
= \frac{1}{2}\Bigl[\sum_{v \in T_t}|p_v - C q_v| - |P_T - C Q_T|\Bigr] \\
&= \min\Bigl\{\sum_{v \in T_t}(p_v - C q_v)_+,\;\sum_{v \in T_t}(C q_v - p_v)_+\Bigr\},
\end{aligned}
\end{equation}
which follows by setting $a_v^+ = (p_v - C q_v)_+$ and $a_v^- = (C q_v - p_v)_+$ so $|p_v - C q_v| = a_v^+ + a_v^-$, $P_T - C Q_T = \sum_{T_t} a_v^+ - \sum_{T_t} a_v^-$, and $\frac{1}{2}[(A^+{+}A^-) - |A^+{-}A^-|] = \min(A^+, A^-)$. Hence $\Delta_T > 0$ iff both sums are nonzero, i.e., $\Pr(X < 1/C) > 0 \wedge \Pr(X > 1/C) > 0$. \qed

\paragraph{Bounded-weight impossibility, worst-case cap, and Cauchy--Schwarz bound.}
First, if a nonnegative weight $f$ on $(0, \infty)$ is both affine ($f(r) = a + b_0 r$) and bounded ($0 \le f(r) \le U_{\max}$), then $b_0 = 0$; therefore every nonconstant bounded importance-weighting rule incurs aggregation bias for at least one tail distribution.
Second, for TIS ($f(r) = \min(r, C)$), Eq.~\eqref{eq:tis_exact} simplifies to $\Delta_T(C) = \sum_{v \in T_t}(C q_v - p_v)_+$ for $0 < C \le P_T/Q_T$ (non-decreasing in $C$) and $\Delta_T(C) = \sum_{v \in T_t}(p_v - C q_v)_+$ for $C \ge P_T/Q_T$ (non-increasing in $C$). Thus $\Delta_T(C)$ is unimodal in $C > 0$, attaining its global maximum at $C^* = P_T / Q_T = 1/\rho_T$ with exact value
\[
\max_{C > 0}\Delta_T(C) = \Delta_T(P_T / Q_T) = \sum_{v \in T_t}\Bigl(p_v - \frac{P_T}{Q_T}q_v\Bigr)_+ = P_T\sum_{v \in T_t}\Bigl(\frac{p_v}{P_T} - \frac{q_v}{Q_T}\Bigr)_+ = P_T \cdot \mathrm{TV}(p|_{T_t}, q|_{T_t}).
\]
Third, rewriting $\psi_f(x) = \min(1, Cx) = \tfrac{1}{2}(1 + Cx - |1 - Cx|)$ gives $\Delta_\alpha = \tfrac{C}{2}(\mathbb{E}[|X - 1/C|] - |\rho_T - 1/C|)$. Setting $d = |\rho_T - 1/C|$ and $\sigma_X^2 = \mathrm{Var}_{p|T_t}(X)$, Cauchy--Schwarz ($\mathbb{E}[|X - 1/C|] \le \sqrt{d^2 + \sigma_X^2}$) yields the distribution-free bound
\[
\Delta_\alpha \;\le\; \frac{C}{2}\Bigl(\sqrt{d^2 + \sigma_X^2} - d\Bigr) \;\le\; \frac{C}{2}\sigma_X,
\]
attained when $d = 0$ on symmetric two-point $X \in \{\rho_T \pm \sigma_X\}$.

\begin{corollary}[Coarse-Graining $f$-Divergence Loss and Monotonicity in $K$]
\label{cor:fdiv}
For concave $f$, define convex $\phi(r) = -f(r) + f(1)$ ($\phi(1) = 0$), $f$-divergence $D_\phi(p \| q) = \sum_v q_v \phi(p_v/q_v)$, and coarse-graining map $\mathcal{C}$ merging $T_t$ into one bin. Under full support ($q_v > 0$),
\begin{equation}
\label{eq:fdiv_loss}
\Delta_T \;=\; \widehat{M}_T - M_T^* \;=\; D_\phi(p \| q) - D_\phi(\mathcal{C}p \| \mathcal{C}q) \;\ge\; 0,
\end{equation}
specializing at $C{=}1$ (TIS) to $\mathrm{TV}(p, q) - \mathrm{TV}(\mathcal{C}p, \mathcal{C}q)$. Moreover, for any nested heads $H_K \subset H_{K'}$ ($K < K'$), $\Delta_{T_K} \ge \Delta_{T_{K'}} \ge \Delta_{T_V} = 0$.
\end{corollary}

\paragraph{Proof of Corollary~\ref{cor:fdiv}.}
Under $q_v > 0$,
\[
\begin{aligned}
D_\phi(p \| q) - D_\phi(\mathcal{C}p \| \mathcal{C}q)
&= \sum_{v \in T_t} q_v \phi(p_v / q_v) - Q_T \phi(P_T / Q_T) \\
&= Q_T f(P_T / Q_T) - \sum_{v \in T_t} q_v f(p_v / q_v)
= \widehat{M}_T - M_T^* = \Delta_T \ge 0,
\end{aligned}
\]
where nonnegativity is the data processing inequality for $f$-divergences; at $C{=}1$, $\phi(r) = (1 - r)_+$ yields exact total variation $\mathrm{TV}(p, q) = \sum_v (q_v - p_v)_+$. For $H_K \subset H_{K'}$, $\mathcal{C}_K$ factors through $\mathcal{C}_{K'}$ by merging $H_{K'}\setminus H_K$ with $T_{K'}$, so the data processing inequality gives $D_\phi(\mathcal{C}_K p \| \mathcal{C}_K q) \le D_\phi(\mathcal{C}_{K'} p \| \mathcal{C}_{K'} q) \le D_\phi(p \| q)$ and hence $\Delta_{T_K} \ge \Delta_{T_{K'}} \ge 0$ (for convex lower clip $f(r){=}\max(r, L)$, the same argument shows $|\Delta_{T_K}|$ decreases monotonically in $K$). \qed

\subsection{Two-Sided MIS and Sequence-Level Power Weighting}
\label{app:proof_mis}

The clipping result in Section~\ref{sec:rq1_persp} depends on concavity. A mask can instead discard mass on either side of an interval, so pooling may raise or lower the estimate. Power weighting preserves concavity but requires a different tail moment.
\begin{corollary}[Sign-Reversing Tail Bias Under Two-Sided MIS]
\label{cor:mis}
For bilateral MIS $f_{\mathrm{MIS}}(r) = r\mathbb{1}[l \le r \le u]$ \citep{jiang2026modal}, $\psi_f(x) = \mathbb{1}[1/u \le x \le 1/l]$ is discontinuous, so $\hat{\alpha}_T^{\mathrm{std,MIS}} = \mathbb{1}[l \le 1/\rho_T \le u]$ incurs interior overestimation ($+\Pr(r \notin [l, u] \mid T_t) \ge 0$) when $1/\rho_T \in [l, u]$ and abrupt exterior underestimation ($-\alpha_T^{\mathrm{MIS}} \le 0$) when $1/\rho_T \notin [l, u]$. Under the log-normal tail model, the smooth band-pass multiplier is
\begin{equation}
\label{eq:mis_alpha}
\hat{\alpha}_T^{\mathrm{MIS}}(\rho_T, \sigma_T, l, u) = \Phi\!\left(\frac{-\log(l\rho_T) + \tfrac{1}{2}\sigma_T^2}{\sigma_T}\right) - \Phi\!\left(\frac{-\log(u\rho_T) + \tfrac{1}{2}\sigma_T^2}{\sigma_T}\right).
\end{equation}
\end{corollary}

\paragraph{Power weighting and SeqSC Esscher integral.}
For strictly concave power weighting $f(r) = r^a$ ($0 < a < 1$), $\psi_f(x) = x^{1-a}$ yields $\Delta_\alpha > 0$ on every non-constant tail. Replacing the homogeneous SeqSC tail moment $\mu_{\mathrm{tail}}^{\mathrm{std}} = Q_T^{1-a} P_T^a$ \citep{seqsc2026} with the log-normal expectation under $\log X \sim \mathcal{N}(\log\rho_T - \tfrac{1}{2}\sigma_T^2, \sigma_T^2)$ gives the closed-form Esscher integral
\[
\mu_{\mathrm{tail}}^{\mathrm{LN}} = P_T\,\mathbb{E}_{p|T_t}[X^{1-a}] = Q_T^{1-a} P_T^a \exp\!\left(-\tfrac{1}{2}a(1-a)\sigma_T^2\right),
\]
validated to $<1.5{\times}10^{-4}$ against 500k Monte Carlo draws (empirical SeqSC / LN-SeqSC runs in Appendix~\ref{app:ext_16k_seq}).

\subsection{Proof of Proposition~\ref{prop:fisher}, Second-Order KL Relation, and Non-Identifiability}
\label{app:proof_fisher}

\paragraph{Second-order KL interpretation of the Dual-Fisher norm.}
For $p_z = \mathrm{softmax}(z)$ and Fisher information $F = \mathrm{diag}(p_z) - p_z p_z^\top$, the KL divergence $D_{\mathrm{KL}}(p_z \| p_{z + \Delta z})$ has zero value and zero gradient at $\Delta z = 0$, and Hessian $F$. For a small natural-gradient logit perturbation $\Delta z = \eta F^\dagger \Delta b$ with $\mathbf{1}^\top \Delta b = 0$, a second-order Taylor expansion gives
\[
D_{\mathrm{KL}}\bigl(p_z \,\|\, p_{z + \eta F^\dagger \Delta b}\bigr)
\;=\; \frac{\eta^2}{2}\,\Delta b^\top F^\dagger F F^\dagger \Delta b + O(\eta^3)
\;=\; \frac{\eta^2}{2}\,\Delta b^\top F^\dagger \Delta b + O(\eta^3)
\;=\; \frac{\eta^2}{2}\|\Delta b\|_{F^\dagger}^2 + O(\eta^3),
\]
since $F^\dagger F F^\dagger = F^\dagger$ on the zero-sum subspace. Thus the square of the Dual-Fisher norm is proportional to the second-order KL change induced by a small natural-gradient perturbation.

\paragraph{Proof of Proposition~\ref{prop:fisher}.}
For $F = \mathrm{diag}(p) - p p^\top$ and any zero-sum $\Delta b \in \mathbb{R}^V$ ($\mathbf{1}^\top \Delta b = 0$), setting $u_v = \Delta b_v / p_v$ gives $Fu = \Delta b$, hence $\|\Delta b\|_{F^\dagger}^2 = \Delta b^\top F^\dagger \Delta b = \sum_{v=1}^V \Delta b_v^2 / p_v$. Since $M = M_H + P_T \alpha_T^*$, every $h \in H_t$ satisfies $b_h^* = c_h - (M_H + P_T \alpha_T^*)p_h$, proving part~(1). For any flat-tail estimate $\hat{c}(\alpha)$, $\hat{M}(\alpha) - M = P_T(\alpha - \alpha_T^*)$, so $\Delta b_h = -p_h P_T(\alpha - \alpha_T^*)$ ($h \in H_t$) and $\Delta b_v = p_v P_H(\alpha - \alpha_T^*) - \delta_v$ ($v \in T_t$), where $\delta_v = c_v - \alpha_T^* p_v$ satisfies $\sum_{v \in T_t} \delta_v = 0$. Substituting into $\sum_v \Delta b_v^2 / p_v$ yields
\[
\|\hat{b}(\alpha) - b^*\|_{F^\dagger}^2
= \bigl(P_H P_T^2 + P_T P_H^2\bigr)(\alpha - \alpha_T^*)^2 - 2 P_H(\alpha - \alpha_T^*)\sum_{v \in T_t} \delta_v + \sum_{v \in T_t}\frac{\delta_v^2}{p_v}
= P_H P_T(\alpha - \alpha_T^*)^2 + \sum_{v \in T_t}\frac{\delta_v^2}{p_v},
\]
proving part~(2). Equivalently, eliminating $F_{TT}$ via the Schur complement gives $S_H = F_{HH} - F_{HT}F_{TT}^{-1}F_{TH} = P_H(\mathrm{diag}(\tilde{p}_H) - \tilde{p}_H\tilde{p}_H^\top)$ ($\tilde{p}_H = p_H / P_H$).

\paragraph{Non-identifiability even with an observed tail draw.}
Take $C=2$, $Q_H=0.94$, $P_H=0.90$, and a smallest transmitted sampler probability of 0.05. Let the learner's probabilities on $(v_0,v_1,v_2)$ be $(0.02,0.04,0.04)$. Suppose we observe $y_t=v_0$ with $q_{v_0}=0.02$. Consider two possible allocations of the remaining sampler mass:
\[
q_{A,T}=(0.02,0.02,0.02),\qquad q_{B,T}=(0.02,0.005,0.035).
\]
Both respect the head ordering and agree on every observation. Under A, no ratio exceeds the cap and $M_T^*=0.10$. Under B, $v_1$ contributes just 0.01, giving $M_T^*=0.07$. The required multipliers are therefore 1 and 0.7. \qed

\subsection{Optimizer Non-Orthogonality, Single-Step Non-Additivity, and Three-Token Analysis}
\label{app:opt_nonorth}

There are three separate questions. Do the projected gradients remain orthogonal? Does adding one correction change the single-step effect of the other? Do the two interventions interact in final training accuracy? Proposition~\ref{prop:opt} addresses the first two. The last depends on the sequence of rollouts and optimizer states and is measured in Table~\ref{tab:opt_2x2}B.

\begin{proposition}[Parameter-Space Non-Orthogonality vs.\ Single-Step Additivity]
\label{prop:opt}
Let $d_m = d_{\mathrm{mass}}$ and $d_w = d_{\mathrm{within}}$ obey $d_m^\top F^\dagger d_w = 0$, with Jacobian $J = \partial z / \partial\theta$ and fixed preconditioner $P$.
(1)~\emph{Parameter-space non-orthogonality:} the projected updates $u_m = P J^\top d_m$ and $u_w = P J^\top d_w$ satisfy $\langle u_m, u_w \rangle = d_m^\top J P^\top P J^\top d_w$, which need not vanish.
(2)~\emph{Single-step additivity vs.\ adaptive non-additivity:} for any affine update map $U(\cdot)$ (such as SGD or frozen-$P$ preconditioning), single-step updates remain linearly additive, so the finite-difference interaction $\mathcal{I}_{\mathrm{opt}} = U(g{+}d_m{+}d_w) - U(g{+}d_m) - U(g{+}d_w) + U(g)$ vanishes identically ($\mathcal{I}_{\mathrm{opt}} \equiv \mathbf{0}$), whereas dynamic adaptive optimizers such as AdamW can exhibit nonzero interaction ($\mathcal{I}_{\mathrm{opt}} \neq \mathbf{0}$).
\end{proposition}

\paragraph{Proof of Proposition~\ref{prop:opt}.}
(1)~With $u_m = P J^\top d_m$ and $u_w = P J^\top d_w$, $\langle u_m, u_w \rangle = d_m^\top J P^\top P J^\top d_w$. In Fisher-whitened coordinates ($F^\dagger = I_2$), taking $d_m = (1, 0)^\top$, $d_w = (0, 1)^\top$ ($d_m^\top d_w = 0$), and $J P^\top P J^\top = \begin{pmatrix} 2 & 1 \\ 1 & 2 \end{pmatrix}$ gives $\langle u_m, u_w \rangle = 1 \neq 0$ (conversely, diagonal $J P^\top P J^\top = \mathrm{diag}(2, 3)$ preserves $\langle u_m, u_w \rangle = 0$ without being proportional to $I_2$).
(2)~For any affine map $U(x) = a_0 + B x$ (SGD or frozen-$P$), $U(g{+}d_m{+}d_w) - U(g{+}d_m) - U(g{+}d_w) + U(g) \equiv \mathbf{0}$. By contrast, coordinate-wise adaptive maps break additivity even in 1D: for one AdamW step from $m_0{=}0, v_0{=}0$ with $\beta_1{=}0, \beta_2{=}0, \epsilon{=}1$, $U(x) = x / (|x| + 1)$; taking $g{=}0, d_m{=}1, d_w{=}1$ on a shared coordinate gives $\mathcal{I}_{\mathrm{opt}} = U(2) - 2U(1) = \frac{2}{3} - 1 = -\frac{1}{3} \neq 0$ (whereas disjoint parameter supports yield $\mathcal{I}_{\mathrm{opt}} = 0$). \qed

\paragraph{Constructive three-token family (generalizing Figure~\ref{fig:overview}c).}
Consider a three-token policy $p = (1{-}2a, a, a)$ with $a \in (0, \tfrac{1}{2})$, so $\nabla_z \log p_H = e_H - p = (2a, -a, -a)$. Let the Scalar Oracle and Full SC ascent gradients be
\[
G_{1\mathrm{D}} = (2s, -s, -s), \qquad G_{\mathrm{Full}} = G_{1\mathrm{D}} + d_{\mathrm{within}} = (2s, -s + \tau, -s - \tau), \qquad s > 0,\; \tau > s,
\]
where $d_{\mathrm{within}} = (0, \tau, -\tau)$ is zero-sum on $T_t$ and orthogonal to $\nabla_z \log p_H$. Under SGD ($u = G$), the first-order gain in $\log p_H$ per unit step size $\eta$ is identical for both estimators:
\[
\frac{\Delta\log p_H^{\mathrm{SGD}}}{\eta} = (2a, -a, -a) \cdot G = 4as + a(s - \tau) + a(s + \tau) = 6as.
\]
Under a first-step AdamW update from zero moments as $\epsilon \to 0^+$, coordinate-wise normalization gives $u_{1\mathrm{D}} = (+1, -1, -1)$ and (since $-s + \tau > 0 > -s - \tau$) $u_{\mathrm{Full}} = (+1, +1, -1)$. Therefore,
\[
\frac{\Delta\log p_H^{1\mathrm{D}}}{\eta} = 4a, \qquad
\frac{\Delta\log p_H^{\mathrm{Full}}}{\eta} = 2a, \qquad
\frac{\Delta\log p_H^{\mathrm{Full}}}{\Delta\log p_H^{1\mathrm{D}}} = \frac{1}{2}.
\]
The ratio is $1/2$ for all $0<a<1/2$ and $\tau>s>0$. Figure~\ref{fig:overview}c uses $(a,s,\tau)=(0.05,0.01,0.015)$, giving an SGD gain of 0.003 and AdamW gains of 0.20 and 0.10. This construction applies equally to first-step RMSProp. It illustrates how normalization can change a single step. It does not establish the cause of the later decline in Figure~\ref{fig:opt_mech}b.

\subsection{Distribution-Free Gap Estimators, Exact Variance, and Fisher Regression}
\label{app:distfree_proof}

We first compare estimators of the mass gap at a fixed prefix. We then examine how much variance remains when a predictor based on the head supplies an initial estimate. Table~\ref{tab:distfree_summary} summarizes the assumptions behind each estimator.
Subtracting a concave supergradient tangent from the TIS gap yields the nonnegative Bregman residual (under $q_v > 0$):
\begin{equation}
\label{eq:breg}
Z_t^{\mathrm{Breg}} = \mathbb{1}[y_t \in T_t]\begin{cases} (r_{y_t} - C)_+, & P_T/Q_T \le C, \\ (C - r_{y_t})_+, & P_T/Q_T > C, \end{cases}
\end{equation}
which obeys $\mathbb{E}[Z_t^{\mathrm{Breg}}] = \Delta_T$ and zero variance when $\Delta_T = 0$, yet contains an unbounded ratio $(r_{y_t} - C)_+$ causing heavy-tail shocks up to $1.6{\times}10^7$ theoretically ($17.3$ empirically on MXFP4; Table~\ref{tab:offline_gap_audit}). Let $W = \mathbb{1}[y_t \in T_t](r_{y_t} - \bar{r}_T)$ with $\bar{r}_T = P_T / Q_T$. Under full support ($q_v > 0$), $\mathbb{E}_q[W] = Q_T(\mathbb{E}_{q|T_t}[r] - \bar{r}_T) = 0$. Therefore $Z_\gamma = Z_t^{\mathrm{TC}} + \gamma W$ satisfies $\mathbb{E}_q[Z_\gamma] = \Delta_T$ for every fixed $\gamma \in \mathbb{R}$, with $\gamma{=}0$ recovering bounded $Z_t^{\mathrm{TC}}$ (Eq.~\eqref{eq:ztc}, which stays unbiased under top-$p$ support gaps since $\min(p_v, Cq_v){=}0$ whenever $q_v{=}0$) and $\gamma = \mathbb{1}[\bar{r}_T \le C]$ recovering $Z_t^{\mathrm{Breg}}$. Minimizing $\mathrm{Var}(Z_\gamma)$ gives
\[
\gamma^* = -\frac{\mathrm{Cov}(Z_t^{\mathrm{TC}}, W)}{\mathrm{Var}(W)}
= \frac{\mathrm{Cov}_{q|T_t}(\min(r, C), r)}{\mathrm{Var}_{q|T_t}(r)} \in [0, 1],
\]
since $\min(r, C)$ is monotone non-decreasing and $1$-Lipschitz.

For any head-observable predictor $\widehat{M}_T$ with offset $\hat{\Delta}_t = \widehat{M}_T^{\mathrm{std}} - \widehat{M}_T$, the model-assisted residual $\widetilde{Z}_t = \mathbb{1}[y_t \in T_t](\widehat{M}_T / Q_T - \min(r_{y_t}, C))$ satisfies $\mathbb{E}[\hat{\Delta}_t + \widetilde{Z}_t] = \Delta_T$. Conditioning on $I_t = \mathbb{1}[y_t \in T_t] \sim \mathrm{Bernoulli}(Q_T)$ via the law of total variance yields the exact decomposition:
\begin{equation}
\label{eq:var_ztilde}
\mathrm{Var}(\widetilde{Z}_t)
= \mathbb{E}[\mathrm{Var}(\widetilde{Z}_t \mid I_t)] + \mathrm{Var}(\mathbb{E}[\widetilde{Z}_t \mid I_t])
= Q_T\,\mathrm{Var}_{q|T_t}[\min(r, C)] + \frac{1 - Q_T}{Q_T}(\widehat{M}_T - M_T^*)^2,
\end{equation}
verified numerically to $<2.9{\times}10^{-12}$ across all seven regimes in Appendix~\ref{app:offline_details} (Eq.~\eqref{eq:tis_exact} to $<1.5{\times}10^{-12}$; all five estimators' biases $<4{\times}10^{-15}$). Minimizing batch 1D Dual-Fisher error $\sum_t P_{H,t} P_{T,t}(\lambda \tilde{d}_t - \Delta_t / P_{T,t})^2$ where $\tilde{d}_t = \hat{\alpha}_{T,t}^{\mathrm{std}} - \hat{\alpha}_{T,t}^{\mathrm{LN}}$ and $\hat{\Delta}_t = P_{T,t} \tilde{d}_t$ cancels $P_{T,t}$ in the numerator:
\[
\hat{\lambda}_F = \frac{\sum_t (P_{H,t} / P_{T,t}) \hat{\Delta}_t Z_t^{\mathrm{TC}}}{\sum_t (P_{H,t} / P_{T,t}) \hat{\Delta}_t^2}
= \frac{\sum_t P_{H,t} \tilde{d}_t Z_t^{\mathrm{TC}}}{\sum_t P_{H,t} P_{T,t} \tilde{d}_t^2},
\]
so $|P_{H,t} \tilde{d}_t Z_t^{\mathrm{TC}}| \le C$ with no bare $1/P_T$ explosion; remaining variance stems from rare tail hits and small denominators in low-drift batches. For two-sided MIS ($[0.2, 5.0]$), bounded sampled $Y_t = \mathbb{1}[y_t{\in}T_t]r_{y_t}\mathbb{1}_{[l,u]}(r_{y_t}) \in [0, u]$ reaches $2.8\%$--$10.1\%$ relative RMSE at $B{=}16\text{k}$, while log-normal MIS (Eq.~\eqref{eq:mis_alpha}) lowers Fisher error $2.1\times$--$2.7\times$. Table~\ref{tab:distfree_summary} summarizes the five TIS tail-gap estimators.

\begin{table}[ht]
\centering
\caption{\textbf{Summary of sampled-token and hybrid TIS tail-gap estimators (Appendix~\ref{app:distfree_proof}).} Here $\bar{r}_T = P_T/Q_T$, $W = \mathbb{1}[y_t{\in}T_t](r_{y_t} - \bar{r}_T)$, $\tilde{d}_t = \hat{\alpha}_{T,t}^{\mathrm{std}} - \hat{\alpha}_{T,t}^{\mathrm{LN}}$, and $\widehat{M}_T$ is a head-observable tail-mass predictor.}
\label{tab:distfree_summary}
\footnotesize
\resizebox{\textwidth}{!}{%
\begin{tabular}{lllll}
\toprule
\textbf{Estimator} & \textbf{Definition} & \textbf{Unbiased (Full / Top-$p$)} & \textbf{Range} & \textbf{Primary Trade-Off} \\
\midrule
Bregman ($Z_t^{\mathrm{Breg}}$) & $\mathbb{1}[y_t{\in}T_t]\bigl((r_{y_t}{-}C)_+\,\text{or}\,(C{-}r_{y_t})_+\bigr)$ & Yes / No & $[0, \infty)$ & Zero variance at $\Delta_T{=}0$; unbounded shocks \\
Tail-Centered ($Z_t^{\mathrm{TC}}$) & $\mathbb{1}[y_t{\in}T_t]\bigl[\min(\bar{r}_T,C) - \min(r_{y_t},C)\bigr]$ & Yes / Yes & $[-C, C]$ & Bounded; rare-hit $(1{-}Q_T)/Q_T$ inflation \\
Control Variate ($Z_\gamma$) & $Z_t^{\mathrm{TC}} + \gamma W$ ($\gamma^* \in [0, 1]$) & Yes / No ($\gamma{\neq}0$) & Unbounded ($\gamma{>}0$) & Interpolates $Z_t^{\mathrm{TC}}$ ($\gamma{=}0$) and $Z_t^{\mathrm{Breg}}$ \\
Model-Assisted ($\hat{\Delta}_t + \widetilde{Z}_t$) & $\hat{\Delta}_t + \mathbb{1}[y_t{\in}T_t](\widehat{M}_T/Q_T - \min(r_{y_t},C))$ & Yes / Yes & Bounded$^*$ & Reduces $(1{-}Q_T)/Q_T$ term via $(\widehat{M}_T{-}M_T^*)^2$ \\
Fisher Regression ($\hat{\lambda}_F$) & $\sum_t P_{H,t}\tilde{d}_t Z_t^{\mathrm{TC}} / \sum_t P_{H,t}P_{T,t}\tilde{d}_t^2$ & Ratio estimator & Bounded num. & Avoids $1/P_T$; noisy at low drift \\
\bottomrule
\end{tabular}}
\vspace{-0.2em}
\begin{flushleft}
\footnotesize $^*$Bounded whenever $\widehat{M}_T/Q_T$ is bounded (e.g., $\widehat{M}_T = P_T\hat{\alpha}_T^{\mathrm{LN}} \le \min(P_T, C Q_T) \implies \widehat{M}_T/Q_T \le C$).
\end{flushleft}
\end{table}

\subsection{Log-Normal Tail Multiplier and Moment-Shift Identity}
\label{app:ln_deriv}

The log-normal assumption serves two purposes. Integrating the capped ratio gives a closed-form multiplier. Changing the sampling distribution from the learner to the rollout policy gives a way to estimate the dispersion from observed tail draws.
Under $v \sim p|_{T_t}$, assume $\log X \sim \mathcal{N}(\log\rho_T - \tfrac{1}{2}\sigma_T^2, \sigma_T^2)$ so $\mathbb{E}_{p|T_t}[X] = \rho_T$. Writing $\log X = \log\rho_T - \tfrac{1}{2}\sigma_T^2 + \sigma_T Z$ with $Z \sim \mathcal{N}(0, 1)$ and $z_T = \log(C\rho_T)/\sigma_T$, the event $CX \ge 1$ equals $Z \ge -z_T + \sigma_T/2$, giving $\Pr(CX \ge 1) = \Phi(z_T - \sigma_T/2)$. Completing the square in the complementary truncated moment gives
\[
C\,\mathbb{E}_{p|T_t}\bigl[X\,\mathbb{1}[CX < 1]\bigr]
= C\rho_T \int_{-\infty}^{-z_T + \sigma_T/2} \frac{1}{\sqrt{2\pi}} e^{-\frac{1}{2}(z - \sigma_T)^2}\,dz
= C\rho_T\,\Phi\!\left(-z_T - \frac{\sigma_T}{2}\right),
\]
establishing Eq.~\eqref{eq:ln_alpha}. For realized tail draws $y_t \sim q|_{T_t}$, the size-biased change of measure $\frac{q_v/Q_T}{p_v/P_T} = X / \rho_T$ shifts the Gaussian mean of $\log X$ from $\log\rho_T - \tfrac{1}{2}\sigma_T^2$ to $\log\rho_T + \tfrac{1}{2}\sigma_T^2$. Consequently, $u_t = (p_{y_t}/P_T)/(q_{y_t}/Q_T) = \rho_T / X_{y_t}$ satisfies $\log u_t \sim \mathcal{N}(-\tfrac{1}{2}\sigma_T^2, \sigma_T^2)$ and $\mathbb{E}_{q|T_t}[u_t] = 1$, whence $\mathbb{E}_{q|T_t}[2k_3(u_t)] = 2\,\mathbb{E}_{q|T_t}[u_t - 1 - \log u_t] = \sigma_T^2 = 2 D_{\mathrm{KL}}(q|_{T_t} \| p|_{T_t})$.

Finally, comparing Uniform ($w_t \equiv 1$) and Bystander ($w_t = 1 + \gamma P_{B,t}$, $\gamma{=}10$) unregularized ratio estimators with $Y_t = 2k_{3,t}^{\mathrm{tail}}$ and $X_t = \sigma_{H,t}^2$ yields the exact moment-shift identity
\[
\lambda_B^2 - \lambda_U^2 = \frac{\gamma\,\mathrm{Cov}(P_B, Y - \lambda_U^2 X)}{\mathbb{E}[(1 + \gamma P_B) X]},
\]
verified to $<3{\times}10^{-16}$ on $P{=}200$ distinct MATH-500 prompts (12,800 tokens).

\section{Implementation, Experimental Protocol, and Calibration Details}
\label{app:algo}

\subsection{Shared Infrastructure and Training Protocol}
\label{app:infra}

We run SkyRL with vLLM samplers on $8{\times}$NVIDIA B200 nodes. Rollouts use temperature 1 and top-$p=1$. We use a TIS cap of 2, a token-mean loss, no warmup, and gradient clipping at 1. The default AdamW settings are $\beta_1=0.9$, $\beta_2=0.999$, and zero weight decay. This update is equivalent to Adam. We retain the implementation name throughout.

On Qwen3-4B, Qwen3.5-35B-A3B, and Llama-8B, we center advantages within groups without dividing by their standard deviation (Dr.GRPO, \citealt{liu2025drgrpo}). On Qwen3.5-4B we use standard-deviation normalization.

\paragraph{Snapshot protocol.}
For the four arms of Table~\ref{tab:opt_2x2}B, the trainer computes $q_{\mathrm{snap}}$ from the frozen BF16 weights at the start of each cycle. The sampled-token weight is
\[
\min(q_{\mathrm{snap},y_t}/q_{y_t},C)\, f(p_{y_t}/q_{\mathrm{snap},y_t}).
\]
We absorb the first factor into the advantage and center the second against $q_{\mathrm{snap}}$. Clipping each factor separately can give a different weight from clipping the product. The four arms share this protocol, so their contrasts isolate changes to centering within it.

Only RSC uses $\beta_{\mathrm{beh}}\ne0$. We vary $\beta_{\mathrm{ref}}\in\{0,0.01,0.02\}$ against the initial policy.

\subsection{Evaluation Benchmarks and Metrics}
\label{app:metrics}

We distinguish the final benchmark averages from the validation metric used during training.
\begin{itemize}
    \item \textbf{Macro4 (4K math benchmarks):} unweighted arithmetic mean of four percentages: MATH-500 (500 problems, greedy/1-sample pass@1), AIME~2024 (30 problems, 16-sample pass@1), AIME~2025 (30 problems, 16-sample pass@1), and out-of-distribution Google IFEval prompt-strict accuracy (541 prompts; \citealt{zhou2023ifeval}).
    \item \textbf{DAPO validation (in-training curves and 35B MoE):} 2-sample pass@1 (temperature $1.0$, $\text{top-}p{=}0.7$, max $4{,}096$ tokens) evaluated on 500 held-out DAPO-Math-17k prompts and 30 AIME~2025 prompts repeated $8\times$ (240 prompt entries, giving 16 samples per AIME~2025 problem). Table~\ref{tab:main_prec} (35B MoE) reports the 500-problem DAPO held-out split and the 16-sample AIME~2025 split separately, whereas Figure~\ref{fig:opt_mech}b reports their combined 740-prompt validation pass@1 at Cycles~5 and~10 (distinct from Macro4).
    \item \textbf{Macro3 (DeepScaleR-16K):} unweighted arithmetic mean of 2-sample pass@1 on OlympiadBench (674 problems; \citealt{he2024olympiadbench}), AIME~2024, and AIME~2025.
\end{itemize}

\subsection{Complete LN-SC Algorithm and Numerical Edge Cases}
\label{app:algo_lnsc}

Algorithm~\ref{alg:lnsc} uses the previous calibration scale for the current batch. Only the adaptive variants exchange two scalar sums across data-parallel workers. The sampler sends the same top-$K$ data for every variant.

\paragraph{Boundary and numerical edge cases.}
We floor each tail mass at $10^{-6}$ before division. For $\sigma_{T,t}\le10^{-4}$ we use the continuous limit $\min(1,C\rho_{T,t})$. Otherwise we clamp the computed multiplier to $[0,\hat\alpha_{T,t}^{\mathrm{std}}]$ to enforce the TIS bound despite roundoff.

\begin{algorithm}[ht]
\caption{\textbf{LN-SC}: Dispersion-Aware Top-$K$ Log-Normal Score Centering ($\beta_{\mathrm{beh}} \equiv 0$; default $K{=}8$, 64~B/token)}
\label{alg:lnsc}
\begin{algorithmic}[1]
\REQUIRE Mini-batch tokens $\{y_t\}$, advantages $\{A_t\}$, sampled log-probs $\{\log q_{t,y_t}, \log p_{t,y_t}\}$, top-$K$ support $H_t$ ($K \ge 2$, default $K{=}8$, $8K$~B/token) and $\{q_{t,h}, p_{t,h}\}_{h \in H_t}$, TIS cap $C{=}2.0$, mode $\in \{\text{Fixed}, \text{Uniform}, \text{Bystander}\}$, prior $(\lambda_0{=}0.8, n_0{=}64)$, bounds $[0.3, 1.6]$, EMA $\beta{=}0.85$.
\STATE Compute $P_{H,t}, Q_{H,t}$, floored tail masses $P_{T,t} = \max(1 - P_{H,t}, 10^{-6})$ and $Q_{T,t} = \max(1 - Q_{H,t}, 10^{-6})$, $\rho_{T,t} = Q_{T,t} / P_{T,t}$, and head dispersion $\sigma_{H,t} = \operatorname{std}_{h \in H_t}(\log q_{t,h} - \log p_{t,h})$.
\STATE Set $\sigma_{T,t} = \lambda_{t-1}\sigma_{H,t}$ (with $\lambda_{t-1} \equiv 1$ in Fixed mode). If $\sigma_{T,t} \le 10^{-4}$, set $\hat{\alpha}_{T,t}^{\mathrm{LN}} = \min(1, C\rho_{T,t})$; otherwise evaluate Eq.~\eqref{eq:ln_alpha} and clamp to $[0, \min(1, C\rho_{T,t})]$.
\STATE Apply the head-only centering loss \citep{marek2026score}: $\mathcal{L}_{\mathrm{center}} = \frac{1}{N}\sum_t A_t \sum_{h \in H_t}\mathrm{sg}[c_{t,h} - \hat{\alpha}_{T,t}^{\mathrm{LN}} p_{t,h}]\log p_{t,h}$.
\STATE In Fixed mode, stop here. Otherwise collect $\mathcal I_{\mathrm{tail}}=\{t:y_t\in T_t\}$.
\STATE For each tail draw, set $u_t=\mathrm{clip}((p_{y_t}/P_{T,t})/(q_{y_t}/Q_{T,t}),e^{-3},e^3)$ and $k_{3,t}^{\mathrm{tail}}=u_t-1-\log u_t$.
\STATE Set $w_t=1$ for Uniform. For Bystander use $w_t=1+10P_{B,t}$ with $P_{B,t}=\sum_{v\in B}p_{t,v}$ computed from the full trainer distribution.
\STATE Sum the two weighted statistics across workers. Keep the previous scale if there are no tail draws globally. Otherwise update
\[
\hat{\lambda}_{\mathrm{mb}}^2 = \frac{\sum_{t \in \mathcal{I}_{\mathrm{tail}}} w_t \cdot 2 k_{3,t}^{\mathrm{tail}} + n_0 \lambda_0^2}{\sum_{t \in \mathcal{I}_{\mathrm{tail}}} w_t \sigma_{H,t}^2 + n_0}, \qquad
\lambda_t \leftarrow \mathrm{clip}_{[0.3, 1.6]}\bigl(\beta \lambda_{t-1} + (1 - \beta)\hat{\lambda}_{\mathrm{mb}}\bigr).
\]
\end{algorithmic}
\end{algorithm}

\subsection{Auxiliary Calibrators and Bystander Token Sets}
\label{app:lexicons}

Iso-SC fits a monotone curve over $\sigma_H\in[0.02,2.0]$ using 16 bins, $n_{0,\mathrm{bin}}=16$, and the pool-adjacent-violators algorithm \citep{barlow1972statistical}.

Snap-SC obtains its top 32 entries locally from $\pi_{\mathrm{snap}}$. This avoids extra sampler communication at $1.28\times$ the trainer step cost. For quadratic damping, we compare the larger of two $k_3$ signals against a step-zero threshold. The signals track U4 tokens and positions with snapshot entropy below 0.2 nats. This combination reaches 60.8\% on W4A16 4B, 93.8\% on ALFWorld, and 3.99 on Crafter.

\paragraph{Token-set selection provenance.}
We fixed the sets before benchmark evaluation without tuning on held-out test data. The sets cover English function words, punctuation and whitespace, and Python syntax.
\begin{itemize}
    \item \textbf{Bys-20 (math/code default):} \texttt{" the"}, \texttt{"The"}, \texttt{" of"}, \texttt{" is"}, \texttt{" to"}, \texttt{" in"}, \texttt{" a"}, \texttt{" and"}, \texttt{" that"}, \texttt{" was"}, \texttt{" for"}, \texttt{" on"}, \texttt{" with"}, \texttt{" as"}, \texttt{" at"}, \texttt{" by"}, \texttt{" from"}, \texttt{" be"}, \texttt{" are"}, \texttt{" this"}.
    \item \textbf{U4 (structured tasks):} \texttt{","}, \texttt{"\textbackslash n"}, \texttt{" "}, \texttt{"\textbackslash uff0c"}. \textbf{U4+EOS} appends stop tokens (\texttt{<|endoftext|>}, \texttt{<|im\_end|>}). \textbf{U8+EOS} adds \texttt{'",'}, \texttt{"<"}, \texttt{">"}, \texttt{"</"}.
    \item \textbf{Bys-50:} Bys-20 plus 30 additional English closed-class articles, prepositions, auxiliaries, and pronouns. \textbf{Code-Bys12:} \texttt{" ="}, \texttt{"0"}, \texttt{" return"}, \texttt{"."}, \texttt{" if"}, \texttt{"\textbackslash n\textbackslash n"}, \texttt{":"}, \texttt{"("}, \texttt{")"}, \texttt{"    "}, \texttt{" for"}, \texttt{" in"}.
\end{itemize}

\subsection{Benchmark Hyperparameter Table}
\label{app:hparams_sec}

Table~\ref{tab:hparams} reports the training configurations. Ranges summarize settings that vary by task. Table~\ref{tab:opt_2x2} gives the optimizer and learning-rate interventions.

\begin{table}[ht]
\centering
\caption{\textbf{Training settings and ranges by benchmark.} The Qwen offline probes use disjoint MATH-500, IFEval, and MBPP+ prompts. See Appendix~\ref{app:offline}.}
\label{tab:hparams}
\resizebox{\textwidth}{!}{%
\begin{tabular}{llllllll}
\toprule
\textbf{Benchmark} & \textbf{Model} & \textbf{Prec.} & \textbf{$R$} & \textbf{$B$ / $G$} & \textbf{LR} & \textbf{Steps} & \textbf{Max Resp.} \\
\midrule
BF16 / FP8 / MXFP4 Math & Qwen3-4B-Base & BF16/FP8/MXFP4 & 16 & 32 / 8 & $1.5{\times}10^{-6}$ & 320 & 4,096 \\
W4A16 4B (INT4-g32) & Qwen3-4B-Base & INT4-g32 & 32 & 32 / 8 & $1.5{\times}10^{-6}$ & 480 & 4,096 \\
W4A16 35B MoE (256-exp) & Qwen3.5-35B-A3B & W4A16 (97\% exp) & 32 & 32 / 8 & $1.5{\times}10^{-6}$ & 320 & 4,096 \\
FP8 248k ($2{\times}2$ / Opt / $\beta_{\mathrm{ref}}$) & Qwen3.5-4B-Base & FP8 & 16 & 16 / 8 & $3{\times}10^{-6}$ (SGD $.01/.03$) & 160 & 4,096 \\
Cross-Family Llama-8B & DS-R1-Llama-8B & FP8 & 64 & 32 / 8 & $3.0{\times}10^{-6}$ & 320 & 4,096 \\
DeepScaleR-Hard 16K & Qwen3-4B-Base & FP8 & 32 & 32 / 8 & $2.0{\times}10^{-6}$ & 320 & 16,384 \\
LiveCodeBench-8k & Qwen3-4B-Base & FP8 / MXFP4 & 16 & 32 / 8 & $1.5{\times}10^{-6}$ & 160 & 8,192 \\
ALFWorld / Crafter & Qwen3-4B-Base & FP8 / BF16 & 64 & 16 / 8 & $1.0{\times}10^{-6}$ & 512--768 & 128 \\
9 Non-Math Domains (10 settings) & Qwen3-4B / Q3.5-4B & FP8 (all 10) & 16--64 & 16--128 / 8 & $1{\text{--}}3{\times}10^{-6}$ & 160--1024 & 96--4096 \\
\bottomrule
\end{tabular}}
\end{table}

\section{Offline Diagnostics and Mechanism Audits}
\label{app:offline}

\subsection{Dual-Fisher Mass Share and Optimizer Non-Orthogonality Measurements}
\label{app:opt_audit}

\paragraph{32-layer Qwen3.5-4B (248k vocabulary).}
On 5,454 tokens, the relative discrepancy in the squared-norm identity of Proposition~\ref{prop:fisher} is below $1.2\times10^{-4}$ (Table~\ref{tab:mass_fraction}, left). For plain SGD at 0.01 and Momentum SGD at 0.002 ($\beta_1=0.9$), the respective values of $\mathrm{KL}(\pi_{\mathrm{snap}}\|\pi_{16})$ are 0.0357 and 0.0338. We also test plain SGD at 0.03.

In a 20-step replay of fixed rollouts, excess out-of-distribution KL for Within Only is 37.7\% for RMSProp, 18.8\% for Momentum SGD, 4.9\% for default AdamW, 3.7\% for SGD, and 0.7\% for AdamW with $\epsilon=10^{-4}$. For Snapshot Full SC the corresponding reported values are 25.1\% for RMSProp, 9.2\% for default AdamW, $-6.3$\% for SGD, and $-4.6$\% for large-$\epsilon$ AdamW. Figure~\ref{fig:opt_mech}b instead uses fresh rollouts over ten cycles.

\paragraph{Additional results for Table~\ref{tab:opt_2x2}A.}
In the order Top-8, Scalar Oracle, Within Only, Snapshot Full SC, the MATH-500 percentages are as follows. A dash indicates an untested configuration.
\begin{center}
\begin{tabular}{lrrrr}
\toprule
Optimizer & Top-8 & Oracle & Within Only & Snapshot Full SC\\
\midrule
SGD (0.01) &70.2&---&70.9&70.7\\
SGD (0.03) &70.1&---&69.4&75.6\\
Momentum SGD &71.0&---&74.5&70.6\\
RMSProp &51.0&---&54.5&43.9\\
AdamW (default) &49.4&40.9&7.8&39.0\\
AdamW ($\epsilon=10^{-4}$) &68.7&69.3&66.3&69.9\\
AdamW ($10^{-6}$ learning rate) &68.3&72.6&77.6&75.1\\
\bottomrule
\end{tabular}
\end{center}
\paragraph{36-layer Qwen3-4B (151k vocabulary).}
Table~\ref{tab:opt_audit_app} (right) measures the error that remains after rescaling a step, $\min_{a\ge0}\|a u_m-u^*\|_2^2/\|u^*\|_2^2$, using the step-60 state. With the Scalar Oracle as reference, the error is 0.0040 for Top-8 LN-SC and 0.0226 for Full SC. Optimizing the step scale and searching $\epsilon\in[10^{-8},10^{-3}]$ reduces the Full SC error to 0.0155.

\begin{table}[ht]
\centering
\caption{\textbf{Left:} Measured 1D mass share of Dual-Fisher error ($K{=}8$, 5,454 real 32L Qwen3.5-4B tokens). \textbf{Right:} Proposition~\ref{prop:opt} measurements across 36 layers of Qwen3-4B (mature Step-60 AdamW state; logit Fisher $\cos{=}{-}0.0026$) and irreducible directional error after optimal LR+$\epsilon$ rescaling.}
\label{tab:mass_fraction}
\label{tab:opt_audit_app}
\footnotesize
\setlength{\tabcolsep}{2.5pt}
\begin{tabular}{lccc}
\toprule
\textbf{32L Q3.5-4B ($K{=}8$)} & \textbf{1D Share} & \textbf{LN Red.} & \textbf{Rel.\ Err.} \\
\midrule
BF16 ($k{=}0$) & 0.0\% & --- & $<10^{-6}$ \\
FP8 ($k{=}0$) & 0.16\% & --- & $<10^{-5}$ \\
MXFP4 ($k{=}0$) & 8.8\% & 64\% & $<1.2{\times}10^{-4}$ \\
W4A16 ($k{=}0$) & 10.5\% & 71\% & $<1.2{\times}10^{-4}$ \\
FP8 Stale ($R{=}64$) & 40.9\% & 78--91\% & $<1.2{\times}10^{-4}$ \\
\bottomrule
\end{tabular}
\hspace{0.6em}
\begin{tabular}{lccc}
\toprule
\textbf{36L Q3-4B Opt./Est.} & $\cos(u_m, u_w)$ & $\|\mathcal{I}_{\mathrm{opt}}\|$ & \textbf{LR+$\epsilon$ Err.} \\
\midrule
SGD / Frozen $P$ & --- & \textbf{0.0000} & --- \\
Dyn.\ AdamW ($10^{-8}$) & $-0.2357$ & 0.0229 & --- \\
Dyn.\ AdamW ($10^{-4}$) & $-0.0534$ & 0.0010 & --- \\
Top-8 LN-SC ($\lambda{=}0.86$) & --- & --- & \textbf{0.0040} \\
Top-32 SC / Full SC & --- & --- & 0.0082 / 0.0155 \\
\bottomrule
\end{tabular}
\end{table}

\subsection{Seven-Regime Offline Tail-Gap Audit (Head-Restricted \texorpdfstring{$P_B$}{P\_B})}
\label{app:offline_details}

Across the 1,400 held-out trials in Table~\ref{tab:offline_gap_audit}, Uniform never increases the mass component of squared Fisher error relative to Top-8 SC. Both this experiment and Table~\ref{tab:prior_controls} use $K=8$, 8,192 calibration tokens, 200 trials per setting, an even prompt split, and prior $(\lambda_0,n_0)=(0.80,64)$. We reset the moving average between trials and report $1-\mathrm{mean}(\mathrm{DF1D})/\mathrm{DF1D}_{\mathrm{Std}}$.

Two differences matter when comparing tables. First, the experiments draw independent rollout pools and simulate staleness with 16 AdamW steps. Qwen3-4B uses 160 prompts here and 120 in the controls. On stale FP8 Qwen3.5-4B the baseline errors are $1.66\times10^{-4}$ and $2.55\times10^{-4}$, respectively.

Second, this experiment restricts $P_{B,t}$ to $B\cap H_t$. The controls and online training sum over all of $B$. On stale FP8 Qwen3.5-4B the respective estimates of $\lambda$ are $1.021\pm0.058$ and $1.002\pm0.041$. The corresponding reductions for Uniform and Bys-20 are 54.9\% and 50.8\% here, compared with 59.6\% and 60.6\% in the controls.

\begin{table}[ht]
\centering
\caption{\textbf{Seven-regime offline audit of distribution-free gap estimators vs.\ LN-SC (head-restricted $P_B$; $K{=}8$, $B_{\mathrm{cal}}{=}8{,}192$, 200 out-of-sample trials).} Conditional std / empirical max shock (theoretical max) for $Z^{\mathrm{Breg}}$ and $Z^{\mathrm{TC}}$, minibatch relative RMSE at $B{=}16\text{k}$, and 1D Dual-Fisher error reduction vs.\ Top-8 SC (\% worse-than-Top-8 in parentheses).}
\label{tab:offline_gap_audit}
\resizebox{\textwidth}{!}{%
\begin{tabular}{lcccccccc}
\toprule
\textbf{Full-Model Regime} & $Q_T$ & $Z^{\mathrm{Breg}}$ cStd / max & $Z^{\mathrm{TC}}$ cStd / @16k & \textbf{LN-Unif} & \textbf{LN-Bys20} & \textbf{Batch $Z^{\mathrm{TC}}$} & \textbf{Fisher $\hat{\lambda}_F$} & \textbf{LN-Resid ($\widetilde{Z}_t$)} \\
\midrule
Q3-4B BF16 Stale R16 & .0091 & .0004 / 0.0 ($8{\times}10^5$) & .006 / 36k\% & \textbf{+45.7\% (0\%)} & +45.2\% (0\%) & $-8573\%$ (56\%) & $-2.8\%$ (1\%) & $-8536\%$ (53\%) \\
Q3-4B BF16 Stale R64 & .0091 & .0003 / 0.0 ($5{\times}10^3$) & .009 / 43k\% & \textbf{+86.4\% (0\%)} & +86.3\% (0\%) & $-8301\%$ (52\%) & $-7.3\%$ (6\%) & $-8213\%$ (50\%) \\
Q3-4B FP8 (36L) & .0088 & .010 / 1.21 ($1.7{\times}10^5$) & .026 / 279\% & \textbf{+55.9\% (0\%)} & +55.8\% (0\%) & $-17.6\%$ (20\%) & +7.1\% (9.5\%) & +27.8\% (10\%) \\
Q3-4B INT4-g32 (36L) & .0098 & .078 / 12.1 ($1.6{\times}10^7$) & .056 / 29.3\% & +59.5\% (0\%) & +58.9\% (0\%) & +38.9\% (5\%) & +52.4\% (3\%) & \textbf{+65.5\% (0.5\%)} \\
Q3-4B MXFP4 (36L) & .0125 & .220 / 17.3 ($2.2{\times}10^6$) & .070 / 23.5\% & +66.9\% (0\%) & +69.4\% (0\%) & +45.4\% (2.5\%) & +64.0\% (0\%) & \textbf{+71.2\% (0\%)} \\
Q3.5-4B 248k FP8 (32L) & .0647 & .036 / 2.61 ($1.1{\times}10^5$) & .067 / 187\% & \textbf{+11.4\% (0\%)} & +2.7\% (25\%) & $-10.9\%$ (36\%) & $-156\%$ (66\%) & +3.4\% (23\%) \\
Q3.5-4B 248k FP8+R16 & .0647 & .064 / 4.30 ($2.0{\times}10^5$) & .087 / 43.2\% & \textbf{+54.9\% (0\%)} & +50.8\% (0\%) & +8.0\% (10\%) & +36.9\% (0.5\%) & +51.8\% (0.5\%) \\
\bottomrule
\end{tabular}}
\end{table}

\subsection{Prior-Strength vs.\ Selectivity Controls (Full-Vocabulary \texorpdfstring{$P_B$}{P\_B})}
\label{app:prior_controls}

Larger weights reduce the relative influence of the prior as well as changing which observations matter. Table~\ref{tab:prior_controls} separates these effects. Constant weights preserve the mean weight, shuffling preserves its distribution, and normalization restores the original prior strength. On W4A16, normalized Bys-20 reduces the mass error by 58.0\%, compared with 53.4\% for constant weights and 53.5\% for shuffled weights. On stale FP8, constant weights already improve the estimate over Uniform, and Bys-20 improves it further.

\begin{table}[ht]
\centering
\caption{\textbf{Offline and online bystander prior-strength vs.\ selectivity controls (full-vocabulary $P_B$; $K{=}8$).} Compares Uniform ($w{\equiv}1, n_0{=}64$), Constant $w{\equiv}\bar{w}_B$ (matching Bys-20 prior $n_0{=}30.2$), Shuffled $w_B$ (matching weight marginal and mean), Normalized Bys-20 ($\tilde{w}_t{=}w_t/\bar{w}_B$, exact prior $n_0{=}64$), and full Bys-20. Offline reports 200-trial ($B_{\mathrm{cal}}{=}8{,}192$) $\hat{\lambda}$, 1D Dual-Fisher error reduction (\%), and reduction (\%) in accumulated bystander gradient error $\|\Delta G_B\|_F^2$ (BysGrad); rightmost column reports online FP8 248k RL (MATH-500 / Macro4 \%).}
\label{tab:prior_controls}
\resizebox{\textwidth}{!}{%
\begin{tabular}{l|ccc|ccc|c}
\toprule
 & \multicolumn{3}{c|}{\textbf{W4A16 INT4-g32 Offline ($\bar{w}_B{=}2.06$)}} & \multicolumn{3}{c|}{\textbf{248k FP8+R16 Offline ($\bar{w}_B{=}2.08$)}} & \textbf{248k FP8 Online RL} \\
\textbf{Calibration Control} & $\hat{\lambda}$ (mean$\pm$std) & DF1D Red. & BysGrad & $\hat{\lambda}$ (mean$\pm$std) & DF1D Red. & BysGrad & \textbf{M500 / Macro4 (\%)} \\
\midrule
Uniform ($w{\equiv}1, n_0{=}64$) & $0.751{\pm}0.111$ & +54.5\% & +53.7\% & $0.942{\pm}0.036$ & +59.6\% & +83.9\% & 2.9 / 14.36 \\
Constant $w{\equiv}\bar{w}_B$ ($n_0{=}30.2$) & $0.748{\pm}0.142$ & +53.4\% & +53.0\% & $0.977{\pm}0.045$ & +60.2\% & +87.4\% & 29.8 / 25.33 \\
Normalized Bys-20 ($n_0{=}64$) & $0.795{\pm}\mathbf{0.079}$ & \textbf{+58.0\%} & +59.6\% & $0.955{\pm}\mathbf{0.031}$ & +60.0\% & +85.4\% & 30.8 / 23.88 \\
Shuffled $w_B$ ($n_0{=}30.2$) & $0.755{\pm}0.164$ & +53.5\% & +54.0\% & $0.976{\pm}0.063$ & +59.9\% & +86.8\% & 37.7 / 30.83 \\
Bys-20 (full) & $0.798{\pm}0.106$ & +57.7\% & \textbf{+59.7\%} & $1.002{\pm}0.041$ & \textbf{+60.6\%} & \textbf{+89.7\%} & \textbf{60.6 / 38.14} \\
\bottomrule
\end{tabular}}
\end{table}

\subsection{Calibration Shift From Scalar MSE to Post-AdamW Update Error}
\label{app:lambda_shift}

We evaluate six criteria on a separate B200 rollout pool with four completions per prompt for 64 prompts. The reference is the Scalar Oracle at the corresponding stage of computation. The first two metrics compare multipliers and logit corrections. The remaining metrics compare parameter gradients or updates. In every configuration, moving from the scalar to the full-model SGD criterion increases the preferred scale. Applying the step-60 AdamW state then lowers it slightly.

\begin{table}[ht]
\centering
\caption{\textbf{Calibration across six error metrics.} The left block reports the minimizing scale for each criterion at $K=8$. The right block compares Uniform with Bys-20, in that order. Random-20 uses 20 random control sets. BB denotes the backbone.}
\label{tab:lambda_shift}
\resizebox{\textwidth}{!}{%
\begin{tabular}{l|cccc|cccc}
\toprule
 & \multicolumn{4}{c|}{\textbf{Optimal $\lambda^*$ Across Evaluation Metrics}} & \multicolumn{4}{c}{\textbf{LN-SC (Uniform) vs.\ LN-SC (Bys-20) (Unif.\ / Bys-20)}} \\
\textbf{Full-Model Regime} & \textbf{Scalar MSE} & \textbf{Dual-Fish.} & \textbf{Rand-20 / BB} & \textbf{SGD / Post-AdamW} & \textbf{Scalar MSE} $\downarrow$ & \textbf{Rand-20 Tot.} $\downarrow$ & \textbf{Full-Model SGD} $\downarrow$ & \textbf{Post-AdamW ($10^{-8}$)} $\downarrow$ \\
\midrule
Q3.5-4B 248k FP8+R16 & 0.50 & 0.70 & 0.90 / 1.00 & 1.05 / 0.95 & \textbf{.0093} / .0108 & 1123 / \textbf{938} & 2.85e-3 / \textbf{2.20e-3} & 1.53e-6 / \textbf{1.20e-6} \\
Q3-4B W4A16 (INT4) & 0.70 & 1.05 & 1.10 / 1.10 & 1.10 / 1.05 & \textbf{.0211} / .0221 & 738 / \textbf{721} & 4.39e-4 / \textbf{4.31e-4} & 9.33e-8 / \textbf{9.25e-8} \\
Q3-4B MXFP4 W4A4 & 0.70 & 1.05 & 1.05 / 1.05 & 1.10 / 1.05 & \textbf{.0244} / .0254 & 1332 / \textbf{1298} & 8.40e-4 / \textbf{7.94e-4} & 1.34e-7 / \textbf{1.27e-7} \\
Llama-8B FP8+R16 & 0.80 & 1.05 & 0.95 / 0.95 & 1.05 / 1.00 & \textbf{.0045} / .0048 & \textbf{201.9} / 205.0 & 4.88e-4 / \textbf{4.77e-4} & 6.96e-7 / 6.96e-7$^*$ \\
\bottomrule
\end{tabular}}
\begin{flushleft}
\footnotesize $^*$On Llama-8B, exact Post-AdamW error is $6.9592{\times}10^{-7}$ for LN-SC (Bys-20) vs.\ $6.9593{\times}10^{-7}$ for LN-SC (Uniform) ($-0.002\%$, essentially tied); Normalized Bys-20 reaches $6.953{\times}10^{-7}$ ($-0.09\%$) and $7.308{\times}10^{-4}$ OOD KL (vs.\ $7.353{\times}10^{-4}$ LN-SC (Uniform)).
\end{flushleft}
\end{table}

\subsection{Communication--Estimation--Optimization Trade-Off Audit}
\label{app:comm_audit}

Table~\ref{tab:comm_est_opt} holds the step-60 optimizer state fixed across twelve estimators within each model. The reference changes across columns. A larger head can improve agreement with Full SC while increasing the distance to the top-8 Scalar Oracle. The online scores are a separate comparison.

\begin{table}[ht]
\centering
\caption{\textbf{Same-source communication--estimation--optimization audit across twelve estimators on full-model rollouts ($y{\sim}q$, identical mature Step-60 AdamW state per regime).} Compares stochastic MC centering ($S{=}8$: unweighted Vanilla Sample-8 at 32~B/token vs.\ TIS-weighted Sample-8 at 64~B/token), deterministic top-$K$ SC ($K{\in}\{4,8,32,128\}$), 64~B/token LN-SC, decoupled Top-32$\to$8 ($K_{\mathrm{comm}}{=}32, K_{\mathrm{corr}}{=}8$), and Full SC on 32L Qwen3.5-4B 248k FP8 ($R{=}16$, $N{=}8{,}181$) and 36L Qwen3-4B W4A16 INT4-g32 ($N{=}8{,}121$). Reports total Dual-Fisher logit error (Pythagorean exact to $<3{\times}10^{-14}$), relative $L_2$ update error vs.\ Scalar Oracle under SGD and mature AdamW ($\epsilon{=}10^{-8}$, with output-head error in parentheses), relative $L_2$ error vs.\ Full SC under $\epsilon{=}10^{-4}$, and matched online FP8 248k MATH-500 (\%).}
\label{tab:comm_est_opt}
\resizebox{\textwidth}{!}{%
\begin{tabular}{lcc|ccccc|cccc}
\toprule
 & & & \multicolumn{5}{c|}{\textbf{32L Qwen3.5-4B 248k FP8 ($R{=}16$)}} & \multicolumn{4}{c}{\textbf{36L Qwen3-4B W4A16 (INT4-g32)}} \\
\textbf{Estimator} & \textbf{Comm.} & $K_{\mathrm{c}}{\to}K_{\mathrm{r}}$ & \textbf{DF Tot.} & \textbf{SGD 1D} & \textbf{Adm8 1D (head)} & \textbf{Adm4 Full} & \textbf{Online M500} & \textbf{DF Tot.} & \textbf{SGD 1D} & \textbf{Adm8 1D (head)} & \textbf{Adm4 Full} \\
\midrule
No SC (Std TIS) & 0 & $0{\to}0$ & .00767 & .1285 & .1184 (.143) & .1269 & 0.2 & .01691 & .1815 & .1891 (.274) & .1631 \\
Sample-8 Vanilla ($S{=}8, f{\equiv}1$) & 32 & $8{\to}8$ & $8.5{\times}10^7$ & .9913 & .8283 (1.09) & .8733 & 30.6$\pm$29.1$^*$ & $1.8{\times}10^8$ & 1.099 & 1.011 (1.14) & .9257 \\
Sample-8 TIS ($S{=}8, C{=}2$) & 64 & $8{\to}8$ & $1.9{\times}10^4$ & .3910 & .4329 (1.02) & .3650 & 43.3 & $5.3{\times}10^8$ & .3531 & .3999 (.977) & .2826 \\
\midrule
Top-4 SC & 32 & $4{\to}4$ & .00480 & .0771 & .0742 (.128) & .0806 & --- & .00814 & .0782 & .0918 (.196) & .0777 \\
Top-8 SC & 64 & $8{\to}8$ & .00330 & .0550 & .0548 (.106) & .0632 & 45.3 & .00559 & .0424 & .0587 (.155) & .0486 \\
LN-SC (Uniform) & 64 & $8{\to}8$ & .00215 & .0288 & .0313 (.072) & .0424 & 37.7$\pm$30.5$^*$ & .00405 & .0212 & .0311 (.086) & .0359 \\
LN-SC (Fixed, $\lambda{=}1$) & 64 & $8{\to}8$ & .00215 & \textbf{.0177} & \textbf{.0195 (.049)} & .0323 & 50.0$\pm$6.8$^*$ & .00401 & .0194 & .0289 (.081) & .0351 \\
LN-SC (Bys-20) & 64 & $8{\to}8$ & .00209 & .0246 & .0269 (.062) & .0393 & 57.1$\pm$4.3$^*$ & .00402 & .0204 & .0299 (.083) & .0355 \\
\midrule
Top-32$\to$8 Refined Scalar & 256 & $32{\to}8$ & .00197 & .0246 & .0277 (.067) & .0374 & --- & .00367 & \textbf{.0127} & \textbf{.0237 (.076)} & .0288 \\
Top-32 SC & 256 & $32{\to}32$ & .00149 & .0403 & .0467 (.125) & .0365 & \textbf{61.1} & .00206 & .0350 & .0675 (.214) & .0167 \\
Top-128 SC & 1,024 & $128{\to}128$ & .00062 & .0261 & .0435 (.144) & .0135 & --- & .00073 & .0336 & .0724 (.237) & .0077 \\
Full SC ($V$) & Full & $V{\to}V$ & \textbf{.00000} & .0281 & .0458 (.154) & \textbf{.0000} & 50.1$\pm$11.8$^*$ & \textbf{.00000} & .0333 & .0791 (.266) & \textbf{.0000} \\
\bottomrule
\end{tabular}}
\begin{flushleft}
\footnotesize $^*$3-seed means$\pm$SD ($[42,101,202]$). At 256~B/token communication, decoupled Top-32$\to$8 uses ranks 9--32 solely to refine the 1D scalar $\hat{\alpha}_{T_8} = (\sum_{v\in H_{32}\setminus H_8} c_v + \min(P_{T_{32}}, C Q_{T_{32}}))/P_{T_8}$ while holding $K_{\mathrm{corr}}{=}8$, lowering mature AdamW ($10^{-8}$) error vs.\ Scalar Oracle $1.69\times$ on FP8 248k and $2.85\times$ on W4A16 compared with Top-32$\to$32. Under $\epsilon{=}10^{-4}$ vs.\ Full SC, increasing $K_{\mathrm{corr}}$ lowers error monotonically.
\end{flushleft}
\end{table}

\section{Extended Benchmarks, Boundary Regimes, and Negative Findings}
\label{app:extended}

\subsection{Sparse-Reward Rollout Telemetry Under Reference-Policy KL}
\label{app:exploration}

Table~\ref{tab:exploration} distinguishes observing a positive reward from reaching a held-out performance threshold. With reference KL, all Sokoban and Minesweeper runs encounter a positive reward, with a median first observation in cycle one. Mean training reward is lower by factors of 4.4 and 3.6, respectively. Across all three tasks, only one of 15 runs reaches the threshold during training and every final evaluation is at most 0.0004.

\begin{table}[ht]
\centering
\caption{\textbf{Rollout telemetry on the three sparse-reward benchmarks ($\beta_{\mathrm{ref}}{=}0$ vs.\ $\beta_{\mathrm{ref}}{=}0.01$).} Reports fraction of runs observing a positive reward ($t_{\mathrm{first}}$, median cycle), fraction reaching eval threshold $t_{\mathrm{learn}}$ (Sokoban $0.05$, Minesweeper $0.04$, Countdown $0.005$), mean mixed-reward group fraction $P_{\mathrm{mixed}}$, mean training reward, and final held-out score.}
\label{tab:exploration}
\resizebox{\textwidth}{!}{%
\begin{tabular}{llccccc}
\toprule
\textbf{Domain} & \textbf{Regime ($n$ runs)} & $t_{\mathrm{first}}$ (med.\ cycle) & $t_{\mathrm{learn}}$ reached & Mean $P_{\mathrm{mixed}}$ & Mean Train Rew. & Final Eval Mean (Max) \\
\midrule
Sokoban & $\beta_{\mathrm{ref}}{=}0$ ($n{=}4$) & 4 / 4 (1.0) & 4 / 4 & 0.171 & 0.0461 & 3.81\% (8.59\%) \\
Sokoban & $\beta_{\mathrm{ref}}{=}0.01$ ($n{=}5$) & 5 / 5 (1.0) & \textbf{0 / 5} & 0.076 & 0.0105 & \textbf{0.00\% (0.00\%)} \\
\midrule
Minesweeper & $\beta_{\mathrm{ref}}{=}0$ ($n{=}4$) & 4 / 4 (1.0) & 4 / 4 & 0.854 & 0.0618 & 0.0847 (0.1052) \\
Minesweeper & $\beta_{\mathrm{ref}}{=}0.01$ ($n{=}5$) & 5 / 5 (1.0) & \textbf{0 / 5} & 0.809 & 0.0171 & \textbf{0.0001 (0.0004)} \\
\midrule
Countdown-Hard & $\beta_{\mathrm{ref}}{=}0$ ($n{=}4$) & 3 / 4 (4.0) & 2 / 4 & 0.006 & 0.0008 & 0.0054 (0.0117) \\
Countdown-Hard & $\beta_{\mathrm{ref}}{=}0.01$ ($n{=}5$) & 4 / 5 (1.0) & \textbf{1 / 5} & 0.003 & 0.0004 & \textbf{0.0000 (0.0000)} \\
\bottomrule
\end{tabular}}
\end{table}

\subsection{Extended 16K Reasoning, Behavior-Policy KL (RSC), and SeqSC Results}
\label{app:ext_16k_seq}

Table~\ref{tab:16k} reports the individual runs behind Figure~\ref{fig:16k}. The 64-byte methods have two seeds each. For the other methods, the reported mean is a single run. Bys-20 has the highest individual score but the lowest mean among the three 64-byte methods.

\begin{table}[ht]
\centering
\caption{\textbf{16K Long-CoT on DeepScaleR-Hard (Qwen3-4B, FP8, $R{=}32$, 320 steps, 2 seeds on all 64~B/token arms).} OlympiadBench / Macro3 pass@1 (\%).}
\label{tab:16k}
\footnotesize
\begin{tabular}{lcccc}
\toprule
\textbf{Method} & \textbf{Comm.\ (B/tok)} & \textbf{Seed 1} & \textbf{Seed 2} & \textbf{2-Seed Mean} \\
\midrule
Top-32 SC ($\beta{=}0$) & 256 & 33.0 / 14.88 & --- & 33.0 / 14.88 \\
Std TIS ($\beta{=}0$) & 0 & 38.8 / 16.81 & --- & 38.8 / 16.81 \\
Top-32 RSC ($\beta_{\mathrm{beh}}{=}.01$) & 256 & 42.2 / 21.85 & --- & 42.2 / 21.85 \\
\midrule
Top-8 SC & 64 & 38.3 / 17.20 & 43.3 / 22.20 & \textbf{40.8} / \textbf{19.70} \\
LN-SC (Uniform) & 64 & 35.0 / 13.88 & \textbf{45.9 / 23.62} & 40.4 / 18.75 \\
LN-SC (Bys-20) & 64 & \textbf{48.1 / 25.48} & 14.3 / 5.89 & 31.2 / 15.69 \\
\bottomrule
\end{tabular}
\end{table}

\paragraph{Composing LN-SC with behavior-policy reverse KL (RSC, $\beta_{\mathrm{beh}}{=}0.01$).}
At $K=8$, adding LN calibration to RSC raises the ALFWorld score from 32.9\% to 90.5\% and the FP8 math score from 29.9\% to 34.8\% at $R=64$. At $K=32$, the FP8 math comparison is 24.3\% for RSC and 43.2\% with calibration.

The KL reference matters under 4-bit quantization. Anchoring to $\mu$ gives 0.2\% / 0.0\% on MXFP4 and 14.8\% on W4A16. With the BF16 rollout-start snapshot as anchor, MXFP4 reaches 50.8\% and W4A16 Top-8 reaches 57.4\%. The latter differs in both anchor and head size from the 3.4\% Top-32 RSC baseline.

\paragraph{Optional-stopping sequence-level SC (SeqSC and LN-SeqSC).}
LN-SeqSC substitutes the log-normal moment derived in Appendix~\ref{app:proof_mis} into SeqSC \citep{seqsc2026}. On MXFP4, Top-8 SeqSC scores 67.7\% compared with 51.0\% for Top-32 SeqSC. Top-8 LN-SeqSC scores 67.0\% and raises Macro4 from 31.85\% to 32.30\%.

On FP8 Qwen3.5-4B ($R=16$, $L=4{,}096$), tight stopping bands truncate stale trajectories early. Top-32 SeqSC reaches 58.8\% on MATH-500 and 41.47\% on Macro4, compared with 56.1\% and 35.45\% for Top-8 LN-SeqSC. The closing-tag rate moves in the opposite direction, from 54.5\% to 87.9\%.

\subsection{Extreme Activation-Quantization Stress Test: Native 4-Bit MXFP4 W4A4}
\label{app:mxfp4}

\begin{figure}[ht]
    \centering
    \includegraphics[width=0.90\textwidth]{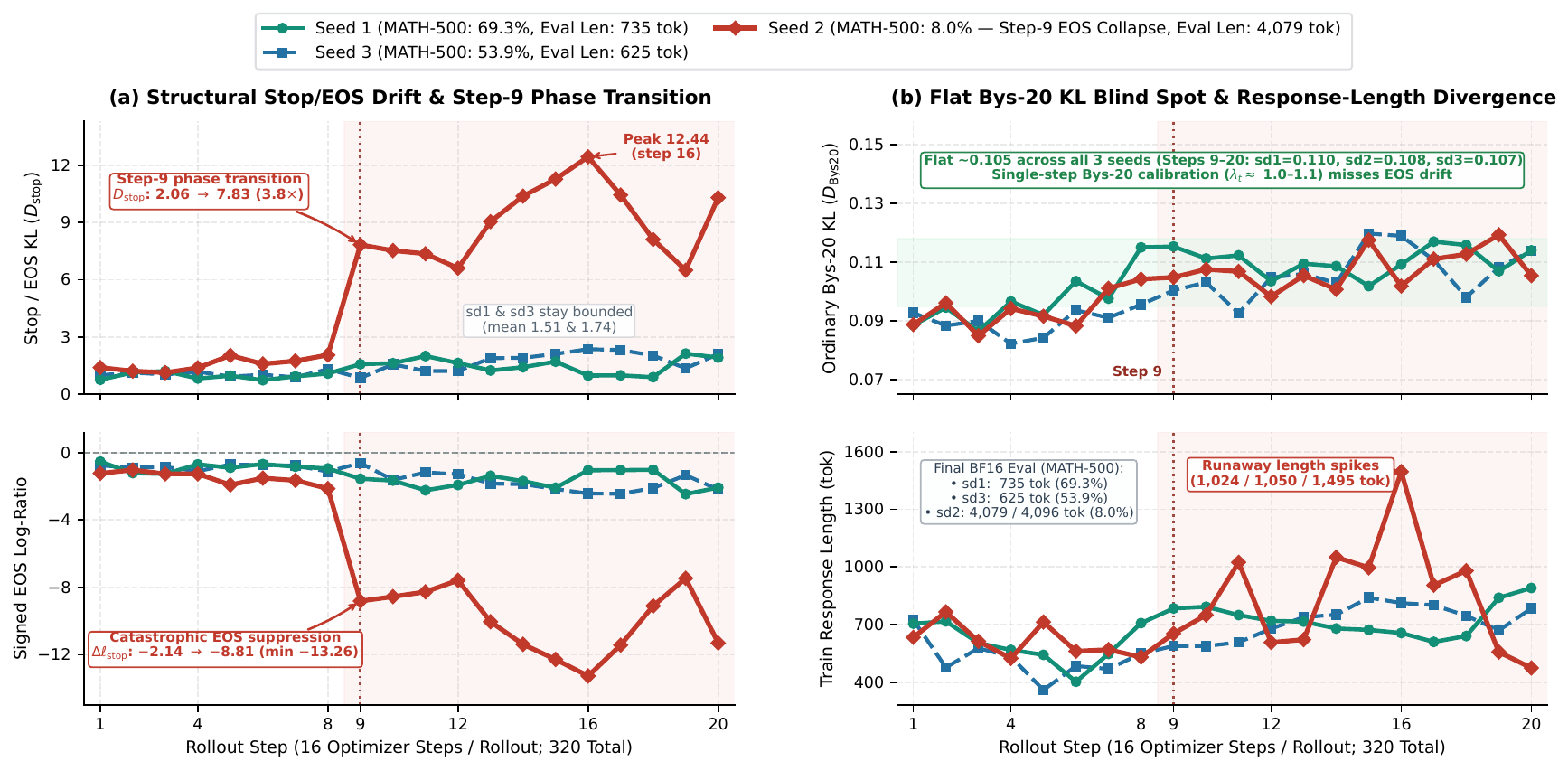}
    \vspace{-0.6em}
    \caption{\textbf{MXFP4 W4A4 3-seed boundary analysis (Qwen3-4B).} Seed~2 diverges at Rollout Step~9 via BF16-vs-MXFP4 Stop/EOS suppression ($D_{\mathrm{stop}}$ $2.06 \to 12.44$), trapping generation at max length while preserving IFEval formatting.}
    \label{fig:mxfp4_3seed}
\end{figure}

\begin{figure}[ht]
    \centering
    \includegraphics[width=0.88\textwidth]{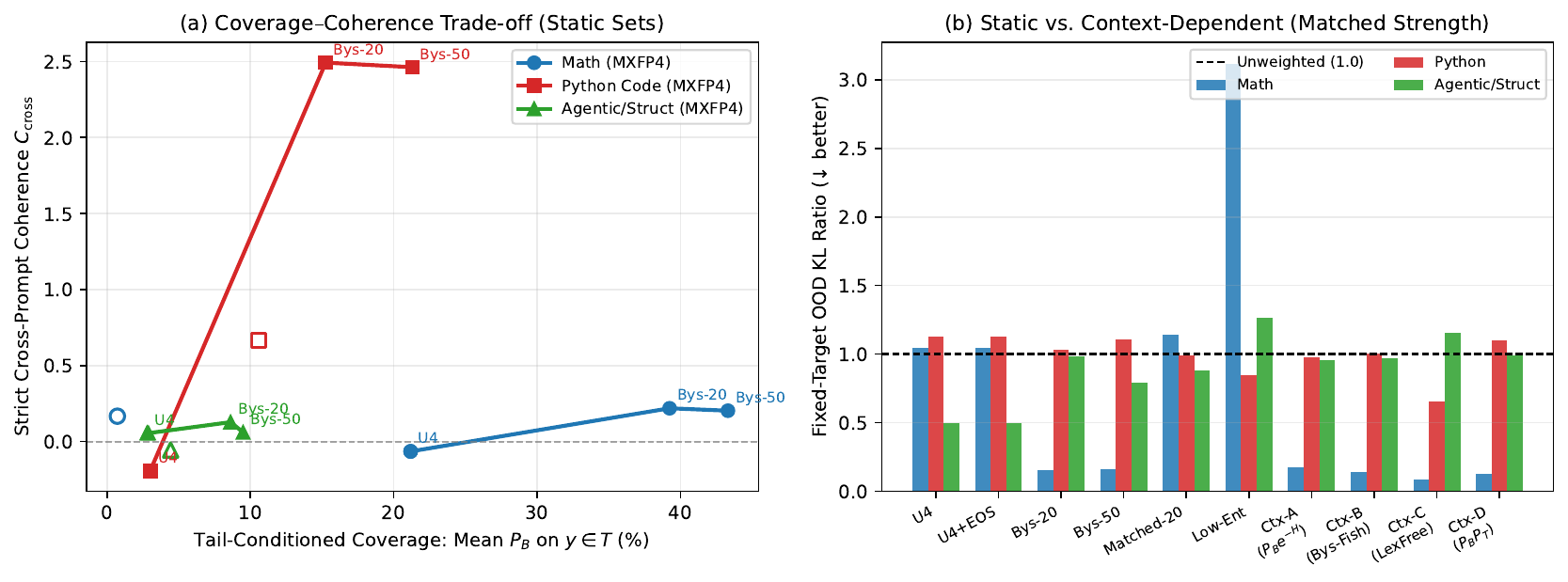}
    \vspace{-0.6em}
    \caption{\textbf{Offline 3-domain bystander comparison (Qwen3-4B, tail-matched strength).} Compact U4/U4+EOS halves Agentic OOD KL ($0.50\times$), matching online ALFWorld performance ($92.7\%$ vs.\ $12.8\%$ LN-SC (Bys-20) and $0.0\%$ LexFree).}
    \label{fig:bystax}
\end{figure}

On eight B200 GPUs, native MXFP4 W4A4 reduces vLLM rollout time from 20.64 seconds in BF16 to 11.75 seconds ($1.76\times$ speedup). We examine three aspects of the resulting mismatch.
\begin{itemize}
    \item \textbf{Multi-seed variance and first divergent rollout (Figure~\ref{fig:mxfp4_3seed}):} Across 3 seeds of LN-SC (Bys-20), MATH-500 spans $[69.3\%, 8.0\%, 53.9\%]$ (mean $43.7\% \pm 31.9\%$; Macro4 $26.0\% \pm 9.3\%$), whereas Top-32 SC ($8.7\%$), Top-8 SC ($19.7\%$), and $\mu$-anchored RSC ($0.0\%$) all collapse. Tracing Seed~2 pinpoints divergence to Rollout Step~9 (opt 129--144), where BF16-vs-MXFP4 Stop/EOS suppression raises stop-token divergence $D_{\mathrm{stop}}$ by $3.8\times$ in one cycle ($2.06 \to 7.83$, peaking at $12.44$; signed EOS log-ratio $\Delta\ell_{\mathrm{stop}}$ drops $-2.14 \to -13.26$), locking responses at 4,079/4,096 tokens while OOD IFEval stays at $53.05\%$.
    \item \textbf{Calibration and step size.} Fixed scales of 0.80 and 1 yield 56.2\% and 59.6\% on MATH-500. At 1.12 the score falls to 15.0\%. Macro4 falls from 31.41\% at 1 to 16.82\% at 1.12. Halving the learning rate to $7.5\times10^{-7}$ gives the highest MATH-500 score to Top-8 SC (58.0\%), followed by Bys-20 (56.5\%) and Uniform (49.8\%). On Macro4, Bys-20 leads at 30.31\%, followed by Top-8 SC at 29.60\% and Uniform at 27.16\%. Table~\ref{tab:mxfp4_k} reports the separate sweep over $K$ with unequal seed counts.
    \item \textbf{Four MXFP4 multi-turn/code domains and 14-arm bystander taxonomy (Table~\ref{tab:full_taxonomy}, Figure~\ref{fig:bystax}):} LN-SC improves over Top-32 SC on all four MXFP4 domains (WebShop $0.0\% \to 53.3\%$, ALFWorld $0.0\% \to 29.6\%$, Crafter $0.00 \to 1.84$, LCB-8k $5.0\% \to 6.88\%$, remaining below BF16 baselines). Across 14 matched Top-8 MXFP4 weighting arms plus 5 ALFWorld and 5 Python Code arms, compact fixed lexicons outperform lexicon-free Fisher sensitivity 3/3 (MXFP4 $69.3\%$ vs.\ $44.8\%$, ALFWorld U4 $92.7\%$ vs.\ $0.0\%$, Code $16.25\%$ vs.\ $14.58\%$), while single-position $R^2$ for $|\hat{\alpha}_T - \alpha_T^*|$ is unchanged by adding $P_B$ ($0.063 \to 0.065$ MXFP4; $0.0737 \to 0.0737$ INT4-g32).
\end{itemize}

\begin{table}[ht]
\centering
\caption{\textbf{Offline 36-layer (W4A16 INT4-g32) and online MXFP4 W4A4 $K$-scaling scan.} Increasing $K$ generally lowers within-tail error (WT), while head dispersion $\sigma_H$ relative error minimizes at $K{=}8$ and 36L AdamW ($10^{-8}$) distance to Scalar Oracle rises $2.5\times$ at $K \ge 64$.}
\label{tab:mxfp4_k}
\resizebox{\textwidth}{!}{%
\begin{tabular}{lcccccccc}
\toprule
$K$ & Comm.\ (B/tok) & $P_H$ & $P_B$ cov. & $\sigma_H$ Rel.\ Err.\ $\downarrow$ & Stat.\ WT $\downarrow$ & 36L AdamW ($10^{-8}$) Std$\to$LN & AdamW ($10^{-4}$) & MXFP4 LN-SC (M500 / Mac4) \\
\midrule
2 & 16 & 0.978 & 0.183 & 0.84 & 4.94 & 22,119 $\to$ 17,186 & 8.86 & 53.6 / 28.56 \\
4 & 32 & 0.993 & 0.185 & 0.64 & 4.70 & 3,427 $\to$ 2,475 & 1.44 & 55.3 / \textbf{34.33} \\
8 & 64 & 0.997 & 0.185 & \textbf{0.58} & 5.25 & 2,592 $\to$ 1,709 & 1.07 & 43.7$\pm$31.9 (3-sd; pk \textbf{69.3}) \\
12 & 96 & 0.998 & 0.185 & 0.65 & 2.56 & 1,200 $\to$ 758 & 0.72 & 20.2 / 15.08 \\
16 & 128 & 0.998 & 0.185 & 0.72 & 1.45 & 832 $\to$ \textbf{620} & 0.74 & 38.4 (2-sd: 22.1, 54.7) \\
32 & 256 & 0.999 & 0.185 & 0.96 & 0.39 & 816 $\to$ 647 & 0.72 & 66.6 / 32.75 \\
128 & 1,024 & 1.000 & 0.185 & 1.00 & 0.22 & 1,571 $\to$ 1,565 & 1.11 & 50.3 / 26.62 \\
Full ($V$) & Full & 1.000 & 0.185 & --- & \textbf{0.00} & 1,563 & 1.12 & --- \\
\bottomrule
\end{tabular}}
\end{table}

\begin{table}[ht]
\centering
\caption{\textbf{Complete 14-arm MXFP4 Math, 5-arm FP8 ALFWorld ($R{=}64$), and 5-arm Python LiveCodeBench-8k bystander taxonomy} (identical Top-8 LN-SC, 64~B/token, $\beta_{\mathrm{beh}} \equiv 0$).}
\label{tab:full_taxonomy}
\footnotesize
\setlength{\tabcolsep}{3.0pt}
\begin{tabular}{lccccccc}
\toprule
\textbf{Calibration Weight $w_t$} & \textbf{MXFP4 $\lambda_{20}$} & \textbf{M500} & \textbf{A24 / A25} & \textbf{IFE} & \textbf{Mac4} & \textbf{ALF.\ (\%)} & \textbf{Code (\%)} \\
\midrule
Low-Entropy ($1 + 10 e^{-H_t}$) & 0.761 & 0.0 & 0.00 / 0.00 & 20.15 & 5.04 & --- & --- \\
EOS-Only (stop tokens only) & 0.871 & 21.9 & 0.83 / 0.62 & 48.80 & 18.04 & --- & --- \\
Unweighted ($w_B{=}0$) & 0.862 & 38.5 & 3.75 / 1.25 & 29.02 & 18.13 & --- & --- \\
U4+EOS (Matched $\bar{w}_T$, ESS=.206) & 0.831 & 24.9 & 1.25 / 0.00 & 47.32 & 18.37 & --- & --- \\
Fisher-Bys ($\sum_B p(1{-}p)$, matched) & 1.055 & 40.5 & 3.75 / 2.50 & 50.09 & 24.21 & 69.7 & \textbf{16.25} \\
Bys-20 + EOS & 0.947 & 41.4 & 7.92 / 6.25 & 48.43 & 26.00 & --- & --- \\
LexFree Fisher-Sens ($e^{-H}(1{-}\sum p^2)$) & 1.001 & 44.8 & 5.42 / 3.12 & \textbf{55.08} & 27.10 & 0.0 & 14.58 \\
Bys-50 (50 function words) & 1.004 & 50.3 & 8.54 / 7.71 & 43.07 & 27.41 & --- & --- \\
U4 (4 punctuation/whitespace) & 0.882 & 51.0 & 10.83 / 4.58 & 48.80 & 28.80 & \textbf{92.7} & --- \\
U8 + EOS & 0.887 & 53.1 & 10.83 / 7.92 & 47.13 & 29.74 & --- & --- \\
Code-Bys12 (Python empirical) & --- & --- & --- & --- & --- & --- & 15.62 \\
Symmetric Fisher ($P_H P_T$) & 0.990 & 61.3 & 10.21 / 5.00 & 49.54 & 31.51 & --- & --- \\
U4 + EOS (universal + stop) & 0.845 & 62.8 & \textbf{15.83} / \textbf{15.42} & 35.49 & 32.38 & 89.4 & 14.58 \\
Freq+Fisher Matched-20 & 0.915 & 58.7 & 8.96 / 10.00 & 53.23 & 32.72 & --- & --- \\
Bys-20 (Seed~1; 3-seed mean 43.7\%) & 1.122 & \textbf{69.3} & 10.00 / 6.25 & 47.13 & \textbf{33.17} & 12.8 & \textbf{16.25} \\
\bottomrule
\end{tabular}
\end{table}

\subsection{Additional Negative Findings}
\label{app:neg_findings}

\begin{itemize}
    \item \textbf{More flexible calibration.} A 16-bin multiplicative fit reaches 66.1\% on W4A16 and 93.8\% on ALFWorld, but falls to 4.0\% on MXFP4 as $\hat\kappa$ drops to 0.676. Fitting dispersion gives 0.1--2.0\%. A seven-feature ridge model diverges at $k=0$. Per-token gating yields 0.0\% on ALFWorld Top-32 and 20.0\% on MXFP4.
    \item \textbf{Mixed precision.} With equal numbers of BF16 and MXFP4 prompt groups, a shared scale yields 29.1\% on MATH-500. Bilateral MIS together with separate scales per sampler gives 54.3\%. Holding MIS fixed, separate scales raise Macro4 from 28.46\% to 31.06\%.
    \item \textbf{Sampling variance.} On FP8 Qwen3.5-4B, unweighted Sample-8 gives $30.6\pm29.1$\% on MATH-500 and $27.31\pm11.33$\% on Macro4. TIS Sample-8 gives 43.3\% and 29.12\% in seed 1. Closing-tag rates are 22.0\% and 53.9\%, respectively. Across comparisons the AdamW update errors are 13--42 times those of LN-SC (Table~\ref{tab:comm_est_opt}). Stratified sampling with eight slots raises variance by factors of 72--122, with cosine similarities of 0.03--0.08 versus 0.875 for LN-SC. Split-sample centering scores 0.0\% on ALFWorld.
    \item \textbf{Combining corrections.} Applying LN-SC without a guard to Top-32 on ALFWorld lowers accuracy from 95.3\% to 55.8\%. Combining LN-SC with an external 4-bit controller on MXFP4 lowers accuracy from 69.3\% to 25.0\% ($I=-83.5$ points).

\end{itemize}

\end{document}